\documentclass[10pt,twocolumn,letterpaper]{article}
\usepackage[pagenumbers]{cvpr}

\usepackage{algorithm}
\usepackage{algorithmic}

\usepackage{placeins}
\usepackage{amsthm}
\newtheorem{theorem}{Theorem}[subsection]
\newtheorem{proposition}[theorem]{Proposition}
\definecolor{cvprblue}{rgb}{0.21,0.49,0.74}
\usepackage[pagebackref,breaklinks,colorlinks,allcolors=cvprblue]{hyperref}
\hypersetup{
  pdftitle={PureLoRA+: Rethinking Joint Training for Multimodal Continual Instruction Tuning},
  pdfauthor={Huiyu Yi, Bogang Zhang, Yongqi Xu, Xu Zhiming, Dunwei Tu, Baile Xu, Furao Shen}
}
\def\confName{CVPR}
\def\confYear{2027}
\title{PureLoRA+: Rethinking Joint Training\\for Multimodal Continual Instruction Tuning}
\author{
Huiyu Yi\textsuperscript{1,2}\quad
Bogang Zhang\textsuperscript{1,2,*}\quad
Yongqi Xu\textsuperscript{1,2,*}\quad
Xu Zhiming\textsuperscript{1,2}\\
Dunwei Tu\textsuperscript{1,2}\quad
Baile Xu\textsuperscript{1,2,\ensuremath{\dagger}}\quad
Furao Shen\textsuperscript{1,2,\ensuremath{\dagger}}\\[3pt]
{\normalsize\textsuperscript{1}School of Artificial Intelligence, Nanjing University, China}\\
{\normalsize\textsuperscript{2}National Key Laboratory for Novel Software Technology, Nanjing University, China}\\
{\tt\small huiyuyi@smail.nju.edu.cn, \{xubaile, frshen\}@nju.edu.cn}\\
{\small\textsuperscript{*}Equal contribution as second authors.\quad
\textsuperscript{\ensuremath{\dagger}}Corresponding authors.}
}

\begin{document}
\maketitle
\begin{abstract}
Full-data joint training is commonly regarded as a performance upper bound for multimodal continual instruction tuning (MCIT).
We revisit this view by comparing a shared adapter, jointly trained experts, and independently trained experts under the same LoRA parameter budget.
Surprisingly, the simple PureLoRA baseline can outperform joint training by learning task-specific adaptations separately and combining experts through soft routing only at inference.
Through update interventions and training trajectories, we reveal two costs of joint optimization: cross-task update interference and asynchronous learning progress.
Fixed-pool routing comparisons further show that expert matching and weight allocation jointly affect generation quality.
These findings motivate \textbf{PureLoRA+}, which improves how independently learned experts are retained and composed.
Expert Checkpoint Selection retains a suitable state for each task based on validation generation quality.
Whitened Prototype Matching estimates within-task covariance to improve prototype matching.
Routing Scale Calibration solves a one-dimensional convex problem to calibrate the concentration of expert weights.
The two routing components share a compact frozen-feature buffer; calibration requires neither raw-image replay nor generative-model forward passes.
On the 34-task FLEX benchmark, PureLoRA+ achieves a MacroScore of 59.80, exceeding one- and three-epoch PureLoRA by 5.21 and 1.90 points, respectively.
UCIT and TriGap show limited routing gains under near-saturated expert matching.
The routing components also improve SAME and DISCO with little additional computation or storage.
\end{abstract}

\section{Introduction}
\label{sec:intro}

\begin{figure}[t]
  \centering
  \includegraphics[width=\linewidth]{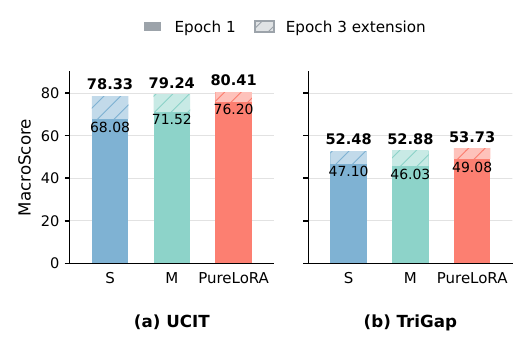}
  \caption{Test $\mathcal M$ of S, M, and PureLoRA on UCIT and TriGap, using expert ranks 16 and 8, respectively. Each benchmark matches the LoRA A/B budget across methods. Solid bars show one-epoch results; hatched extensions mark three-epoch scores.}
  \label{fig:intro-smp}
\end{figure}

Multimodal continual instruction tuning (MCIT) requires a multimodal model to acquire new capabilities sequentially while continuing to answer earlier tasks with limited access to historical data.
Pretrained vision--language models~\cite{Liu_2024_CVPR,bai2023qwenvlversatilevisionlanguagemodel} provide general visual understanding and language generation capabilities, while LoRA~\cite{hu2022lora} enables task adaptation with relatively few parameters.
Training multiple tasks together is naturally appealing: capabilities learned from one task may benefit another.
Full-data joint training further allows the model to revisit every task throughout training, eliminating catastrophic forgetting.
It is therefore commonly used as an upper-bound reference for continual learning.

We begin with S, a joint model in which all tasks share a single LoRA.
In sequential fine-tuning, CoIN~\cite{NEURIPS2024_6a45500d} shows that replacing a single LoRA with routable experts can encourage specialization and mitigate forgetting.
We bring this question to joint training: under the same LoRA parameter budget, we train multiple experts and their router together on all tasks, obtaining M.
PureLoRA~\cite{yi2026flex}, in contrast, trains one LoRA independently for each task and combines experts only at inference, providing a minimal baseline for task-independent adaptation.
The comparison in Fig.~\ref{fig:intro-smp} reveals a surprising result: independently trained PureLoRA achieves higher full-test scores on both UCIT and TriGap.
This prompts us to reconsider whether joint training should serve as a performance upper bound.
Why can a simple method that learns tasks separately outperform a joint model with access to all training data?

Through update interventions and analyses of training trajectories, we identify two costs of joint training.
Updates from other tasks can weaken capabilities already acquired by the current task, and different tasks reach their best performance at different training stages.
Independent experts preserve a separate set of parameters for each task and allow each task to retain a suitable training state.
However, standard PureLoRA trains every expert for the same number of epochs, leaving this freedom to select states independently unused.

At inference, PureLoRA combines experts according to the similarity between the input image and question and task prototypes.
Routing comparisons with a fixed expert pool show that both expert selection and weight allocation affect the quality of generated answers.
With distinctive task inputs, prototype matching can already approach perfect task identification.
As expert pools grow and input formats overlap, matching and weight allocation become more consequential~\cite{yi2026flex}.
With the same similarity scores, soft composition can outperform hard selection.
Standard PureLoRA nevertheless fixes both the cosine metric and routing scale, leaving these choices untuned.

Motivated by this analysis of PureLoRA and joint training, we propose \textbf{PureLoRA+}.
During training, Expert Checkpoint Selection (ECS) generates answers on the current task's validation set and uses that task's evaluation metric to choose which checkpoint to retain.
For expert composition, Whitened Prototype Matching (WPM) estimates within-task variation from a small buffer of replay features, reducing the influence of unstable directions on similarity.
Routing Scale Calibration (RSC) uses the same feature buffer and source labels to determine how concentrated the expert weights should be.
WPM can change the ranking of experts, while RSC adjusts their relative weights for a given ranking.
Experts still learn separately; data guide which states to retain and how to combine them.

Our contributions are threefold:
\begin{itemize}[wide=0pt,labelsep=0.4em]
  \item \textbf{We systematically examine joint training as a performance upper bound.}
  We compare a shared adapter, jointly trained experts, and independently trained experts, and use update interventions and training trajectories to explain their performance differences.

  \item \textbf{We analyze the strengths and untapped potential of PureLoRA's independent training and soft routing.}
  We investigate how separate parameters protect task capabilities and how expert selection and soft composition affect generation, identifying expert checkpoints, matching metrics, and routing scales as three directions for improvement.

  \item \textbf{We propose PureLoRA+.}
  ECS, WPM, and RSC retain suitable expert states for individual tasks and improve expert matching and composition using a small shared feature buffer.
  PureLoRA+ reaches 59.80 MacroScore on 34-task FLEX, and its routing components also improve SAME and DISCO.
\end{itemize}

\section{Related Work}
\label{sec:related-work}

\subsection{Multimodal Continual Instruction Tuning}

MCIT expands model capabilities through sequential instruction tuning, with retention of earlier tasks as a central challenge~\cite{NEURIPS2024_6a45500d}. Methods stabilize shared experts, as in MoELoRA and SAME~\cite{NEURIPS2024_6a45500d,pmlr-v306-xie26v}, or expand, decompose, and select task parameters, as in PureLoRA, ProgLoRA, HiDe-LLaVA, and DISCO~\cite{yi2026flex,yu-etal-2025-progressive,guo-etal-2025-hide,Guo_2025_ICCV}. Other approaches use embedding or prompt expansion~\cite{cao2024continualllavacontinualinstruction,zeng-etal-2025-modalprompt}, regularization~\cite{pmlr-v267-chen25n}, or parameter isolation~\cite{zhao2025llavacmoecontinualmixtureexperts,zhao2025mllmclcontinuallearningmultimodal}.

Task competition and unequal learning rates are also central to multi-task learning, motivating task grouping, gradient coordination, and dynamic balancing~\cite{caruana1997multitask,pmlr-v119-standley20a,NEURIPS2020_3fe78a8a,NEURIPS2021_9d27fdf2,pmlr-v80-chen18a}. We examine their effects on MCIT expert training.

\subsection{Expert Composition and Routing}

Methods compose independent task LoRAs at inference using different selection and weighting signals: unsuitable experts may introduce irrelevant updates, while single-expert selection may forgo useful cross-task contributions. AdapterFusion separates task adaptation from knowledge composition~\cite{pfeiffer-etal-2021-adapterfusion}. Arrow selects experts by aligning hidden states with representative LoRA directions~\cite{pmlr-v235-ostapenko24a}; Latent-LoRA estimates task weights from a Gaussian mixture over frozen embeddings~\cite{azghan2026latent}; FLEX formulates task identification as class-incremental learning and incorporates multi-prototype, random-projection, and reconstruction-based classifiers~\cite{yi2026flex,pmlr-v306-yi26e,NEURIPS2023_2793dc35,Yu_2024_CVPR}.

\section{Problem Setup and Comparison Framework}
\label{sec:framework}

\subsection{Multimodal Continual Instruction Tuning}
The model sequentially learns $T$ tasks with training sets $\mathcal D_i$. Input $x=(I,Q)$ contains an image and a text instruction, possibly with conversation history. After training task $t$, it is tested on tasks $1,\ldots,t$ without task identities at inference. Continual learning accesses only current-task data and bounded historical replay; joint training accesses all task training sets simultaneously.

The compared models freeze the pretrained backbone and learn LoRA adaptation parameters. P/M training averages valid tokens within each current answer, excluding inputs, historical answers, and padding; S's loss reduction is specified in Supplement~A.4. Generated answers are evaluated with each task's official metric; their arithmetic mean is the MacroScore $\mathcal{M}$.

\subsection{S, M, and PureLoRA}
We compare three learning strategies. S jointly trains one rank-$(T\times r)$ LoRA on all tasks. M jointly trains $T$ rank-$r$ experts and their routers. PureLoRA (P) independently trains one rank-$r$ expert per task. All three have equal LoRA A/B parameter counts over the same adapted modules. S to M compares a shared adapter with expert mixtures; M to P compares joint with independent learning.

For M and P, adapted module $\ell$ processes token $u$ as
\begin{equation}
h'_{\ell,u}=W_{0,\ell}h_{\ell,u}
+\kappa\sum_iq_{\ell,u,i}B_{\ell,i}A_{\ell,i}h_{\ell,u},
\label{eq:expert-mixture}
\end{equation}
where $h_{\ell,u}$ is the module input, $W_{0,\ell}$ is frozen, $A_{\ell,i},B_{\ell,i}$ are expert factors, and $\kappa$ is the LoRA scale. Let $\Theta_0$ and $\Theta_i$ denote the frozen backbone and expert $i$ parameters. M's linear routers compute softmax weights from $h_{\ell,u}$, varying across modules and tokens; the answer loss jointly trains all experts and routers. P updates only $\Theta_i$ on task $i$ and combines frozen experts at inference.

P uses nearest-class-mean (NCM) matching~\cite{mensink:hal-00817211}. Let $u_m(x)\in\mathbb R^{d_m}$ be the normalized frozen image or current-instruction feature and $\nu_i^m$ its mean training-feature prototype for task $i$, with $m\in\{I,Q\}$. With routing scale $\alpha$ (default 28),
\begin{equation}
\begin{aligned}
s_i^{\mathrm{NCM}}(x)
&=\tfrac12\bigl[\cos(u_I(x),\nu_i^I)+\cos(u_Q(x),\nu_i^Q)\bigr],\\
q_i^P(x)&=\frac{\exp\{\alpha s_i^{\mathrm{NCM}}(x)\}}
{\sum_{j=1}^{t}\exp\{\alpha s_j^{\mathrm{NCM}}(x)\}}.
\end{aligned}
\label{eq:ncm-score}
\end{equation}
Missing modalities are excluded from the average. Text matching encodes only the current instruction, excluding historical answers. Weights are computed once before each generation and fixed across all adapted modules and generated tokens: $q_{\ell,u,i}=q_i^P(x)$. P1 and P3 denote expert pools independently trained for one and three epochs; numbers following M likewise indicate training epochs.

\subsection{Joint Hard Routing}
\label{sec:joint-router}
With P's expert pool frozen, we train a linear classifier on all task training data using source-task labels and task-balanced cross-entropy, obtaining joint hard routing $P_{\mathrm{JR}}$. The classifier reads frozen image--text features and modality-validity indicators, selects one expert before generation, and fixes that choice across all modules and generated tokens. Like S and M, $P_{\mathrm{JR}}$ accesses all training data and serves as an ``upper-bound'' reference for the independently trained expert paradigm under full-data access.

P, NCM hard routing, and $P_{\mathrm{JR}}$ share the same expert pool. They compare soft composition with hard selection under identical NCM scores, and prototype matching with full-data learned matching under hard selection. Complete objectives, parameter counts, and representational relations appear in Supplement~B.

\section{Independent Learning and Expert Routing}
\label{sec:analysis}

\subsection{Joint and Independent Training}
After three epochs, P scores 80.408 on UCIT and 53.732 on TriGap, compared with 79.242 and 52.884 for M (Fig.~\ref{fig:intro-smp}). LoRA A/B budgets are matched across methods within each benchmark. FLEX shows a different outcome after three epochs: M reaches 60.926 versus P's 57.903 (Table~\ref{tab:expert-retrieval}). Joint training's benefit therefore depends on the task setting. We examine parameter updates, learning progress, and inference routing. Section~\ref{sec:expert-retrieval} examines fixed-expert retrieval on FLEX.

\subsection{Cross-Task Update Interference}
\label{sec:interference}
Training on one task in M modifies experts also used by other tasks. We examine how these shared updates affect CLEVR by comparing interleaved, target-only, and other-task updates from the same starting state. Branches that update CLEVR use identical target data.

\begin{table}[t]
\centering
\small
\caption{Cross-task update interference on UCIT, measured by CLEVR accuracy (\%).}
\label{tab:interventions}
\begin{tabular}{@{}lr@{}}
\toprule
Update branch & CLEVR\\
\midrule
Starting model & 80.43\\
Interleaved tasks & 82.17\\
Target task only & \textbf{83.40}\\
Other tasks only & 79.60\\
Other-task learning rate $\times0.5$ & 82.80\\
\bottomrule
\end{tabular}
\end{table}

Target-only updates yield the highest CLEVR score, even though interleaved updates also improve over the starting model (Table~\ref{tab:interventions}). Halving the other-task learning rate improves over full-rate interleaving while retaining the same update schedule. Other-task updates can therefore limit the benefit of target-task training. P does not modify expert $i$ when training task $j$, preserving expert $i$'s single-expert function and leaving expert composition to inference. Supplement~D provides full settings, FLEX diagnostics, and theoretical derivations.

\subsection{Asynchronous Learning Progress}
\label{sec:timing}
\begin{figure}[t]
\centering
\includegraphics[width=\linewidth]{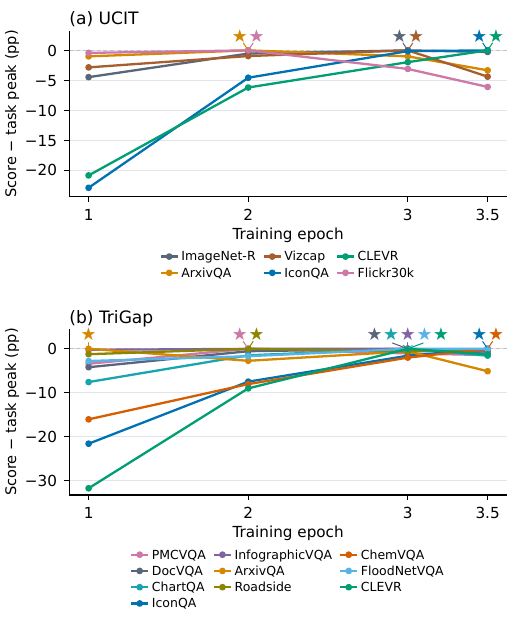}
\caption{M's per-task scores relative to their maxima: (a) UCIT; (b) TriGap, with rank 16 per expert. Zero is each task's best measured score; stars mark peak epochs.}
\label{fig:task-epoch-curves}
\end{figure}

Figure~\ref{fig:task-epoch-curves} shows different task-specific peak epochs. On UCIT, ArxivQA and Flickr30k peak at epoch 2, while IconQA and CLEVR peak at epoch 3.5. On TriGap, ArxivQA peaks at epoch 1, while IconQA and ChemVQA peak at epoch 3.5. Continuing joint training therefore improves some tasks while others decline, requiring a shared checkpoint to trade off their progress. P stores task parameters independently, allowing experts from different training stages to coexist. This motivates selecting each task's retained state by its validation generation quality. Supplement~D.4 quantifies the cost of a shared checkpoint.

\subsection{Soft Routing Approaches Joint Routing}
\label{sec:soft-routing}
We vary the routing scale $\alpha$ in Eq.~\eqref{eq:ncm-score} with the one-epoch FLEX expert pool fixed. NCM soft routing improves from 54.596 at $\alpha=28$ to 56.272 at $\alpha=80$. NCM hard routing scores 54.261, and full-data $P_{\mathrm{JR}}$ scores 56.394. With a suitable scale, simple NCM soft routing comes within 0.122 points of $P_{\mathrm{JR}}$, approaching the performance of a router trained on all task data.

\begin{figure}[t]
\centering
\includegraphics[width=\linewidth]{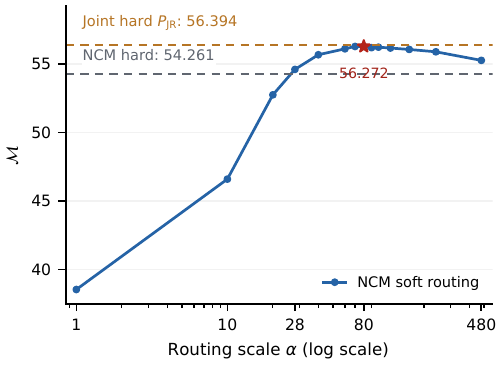}
\caption{Routing scale on FLEX. The solid curve shows NCM soft routing; dashed lines show NCM hard and full-data joint hard routing. The star is the best measured soft-routing score.}
\label{fig:routing-scale}
\end{figure}

This result identifies two opportunities: improving the metric for expert ranking and calibrating the scale for weight concentration. Standard PureLoRA uses a fixed cosine metric and a manually chosen scale, leaving both choices open to data-driven refinement.

\section{PureLoRA+}
\label{sec:method}

\begin{figure*}[t]
\centering
\includegraphics[width=\textwidth]{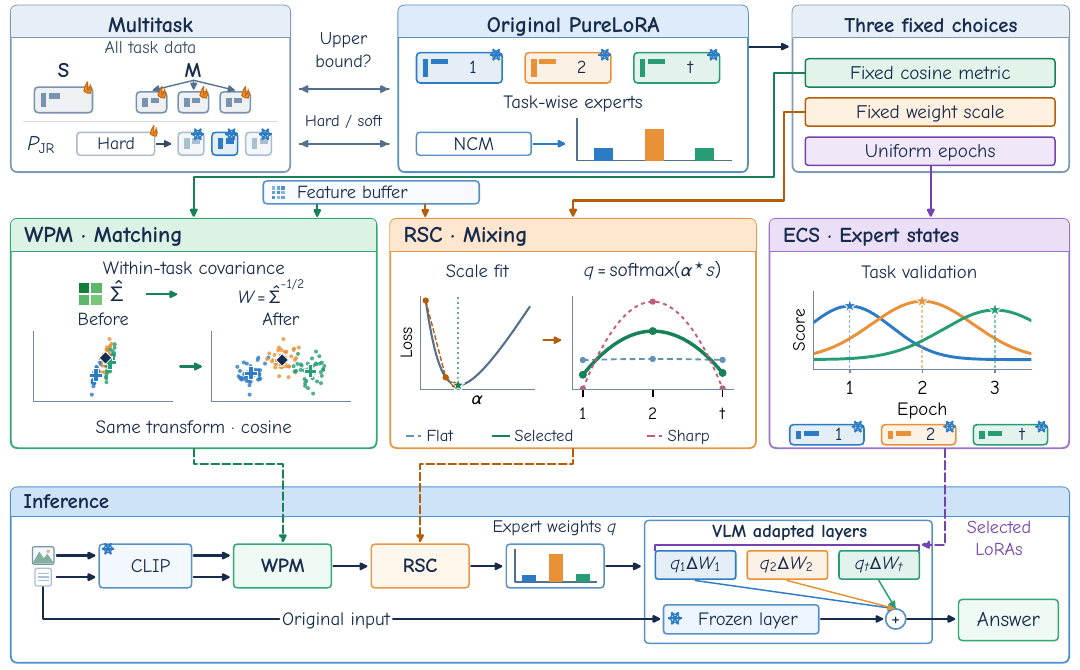}
\caption{PureLoRA+ framework. ECS selects expert states; WPM and RSC share a feature buffer to improve matching and weight allocation. Fused image--text scores yield fixed expert weights for generation. Flames/snowflakes denote trainable/frozen modules; curves and point clouds illustrate the mechanisms.}
\label{fig:purelora-plus-overview}
\end{figure*}

Building on these findings, PureLoRA+ retains independently trained task experts and improves their state selection and inference composition (Fig.~\ref{fig:purelora-plus-overview}). Expert Checkpoint Selection (ECS) retains a suitable checkpoint for each task. Using a shared feature buffer, Whitened Prototype Matching (WPM) exploits within-task variation to improve expert matching, while Routing Scale Calibration (RSC) automatically calibrates the mixture scale from data.

\subsection{Expert Checkpoint Selection}
\label{sec:ecs}

For task $i$, we split training data into $\mathcal D_i^{\mathrm{fit}}$ and temporary validation data $\mathcal V_i$ by original conversation and image groups, keeping each group in one partition. Training updates only the current expert and saves states $\Theta_i^{(e)}$ at candidate checkpoints $e\in\mathcal E_i$.

For each validation input, we generate an answer using task $i$'s expert and evaluate the entire validation set with the task's official metric $m_i$. Writing $\mathcal Y_i=\{y\}_{(x,y)\in\mathcal V_i}$ for the reference answers, we obtain
\begin{equation}
\begin{aligned}
\hat y_i^{(e)}(x)
&=\operatorname{Decode}(\Theta_0,\Theta_i^{(e)},x),\\
\widehat S_i(e)
&=m_i\!\left(\{\hat y_i^{(e)}(x)\}_{x\in\mathcal V_i},\mathcal Y_i\right).
\end{aligned}
\label{eq:ecs-score}
\end{equation}
We select
\begin{equation}
e_i^\star\in\underset{e\in\mathcal E_i}{\arg\max}\;\widehat S_i(e),
\quad \Theta_i^\star=\Theta_i^{(e_i^\star)},
\label{eq:ecs-select}
\end{equation}
breaking ties with a fixed, predefined ordering of the candidates. The final expert pool consists of the selected states $\Theta_i^\star$.

All candidates share the validation set and use the current task's expert. Selection retains complete $A/B$ parameters from one checkpoint per task; after current-task data are released, only the selected expert and bounded feature cache remain.

\subsection{Whitened Prototype Matching}
\label{sec:wpm}

We sample group-disjoint geometry and calibration sets $\mathcal G_i$ and $\mathcal C_i$ only from $\mathcal D_i^{\mathrm{fit}}$, grouping by original images and conversations. Each set retains up to 512 question--answer units, using its actual size when fewer are available. The two subsets form one shared per-task buffer of at most 1,024 frozen image--text feature pairs, with modality masks and source labels. Both streams are normalized, stored in FP16, and renormalized when read. Inference uses the same quantization and normalization procedure, yielding $\bar u_m(x)$.

Cosine matching treats all directions equally and can be affected by within-task variation in backgrounds, layouts, or wording. WPM estimates this variation from within-task residuals and transforms inputs and prototypes identically, following the principle of within-class covariance normalization~\cite{hatch06_interspeech}.

With multiple experts available at stage $t$, let $\mathcal G_i^m$ contain geometry samples with valid modality $m$, with $n_i^m=|\mathcal G_i^m|$ and $N_m=\sum_{i=1}^{t}n_i^m$. The task prototypes and global mean are
\begin{equation}
\begin{aligned}
\mu_i^m&=\frac{1}{n_i^m}\sum_{x\in\mathcal G_i^m}\bar u_m(x),\\
c_m&=\frac{1}{N_m}\sum_{i=1}^{t}\sum_{x\in\mathcal G_i^m}\bar u_m(x).
\end{aligned}
\label{eq:wpm-means}
\end{equation}
With the within-task residual $r_{i,m}(x)=\bar u_m(x)-\mu_i^m$, the within-task covariance is
\begin{equation}
S_m=\frac{1}{N_m}\sum_{i=1}^{t}\sum_{x\in\mathcal G_i^m}
r_{i,m}(x)r_{i,m}(x)^\top.
\label{eq:wpm-covariance}
\end{equation}
Keeping the means in Eq.~\eqref{eq:wpm-means} unchanged when constructing residuals, we stabilize finite-sample estimation with oracle approximating shrinkage (OAS)~\cite{5484583}:
\begin{equation}
\begin{aligned}
\widehat\Sigma_m
&=(1-\lambda_m)S_m
+\lambda_m\frac{\operatorname{tr}(S_m)}{d_m}\mathbf I_{d_m},\\
W_m&=\widehat\Sigma_m^{-1/2},
\end{aligned}
\label{eq:wpm-transform}
\end{equation}
where OAS estimates $\lambda_m$. Each modality has one shared covariance matrix and transformation.

We subtract the same global mean from the input and each task prototype, then apply the same transformation:
\begin{equation}
\begin{aligned}
v_m(x)&=W_m\bigl(\bar u_m(x)-c_m\bigr),\\
b_i^m&=W_m\bigl(\mu_i^m-c_m\bigr).
\end{aligned}
\label{eq:wpm-features}
\end{equation}
Their matching score is
\begin{equation}
s_i^m(x)=\frac{v_m(x)^\top b_i^m}
{\|v_m(x)\|_2\|b_i^m\|_2}.
\label{eq:wpm-score}
\end{equation}
Equation~\eqref{eq:wpm-score} is a centered cosine under the metric $\widehat\Sigma_m^{-1}$: directions with larger within-task variance receive less weight, so WPM can change expert rankings. Supplement~B.5 gives the expanded identity.

To combine image and text scores, let $o_m(x)$ indicate whether the input actually contains modality $m$, and let $p_i^m$ indicate whether expert $i$ has a corresponding prototype. Define $\omega_i^m(x)=o_m(x)p_i^m$ and the eligible expert set $\mathcal A_t(x)=\{i\leq t:\sum_m\omega_i^m(x)>0\}$. For an eligible expert, the fused score is
\begin{equation}
s_i(x)=\frac{\sum_{m\in\{I,Q\}}\omega_i^m(x)s_i^m(x)}
{\sum_{m\in\{I,Q\}}\omega_i^m(x)}.
\label{eq:modality-fusion}
\end{equation}
When both modalities are valid, they receive equal weight; when one is missing, only the other is used. Modality validity comes from the original input records. Blank images inserted by the encoding pipeline are excluded from visual matching.

For cosine matching, we directly compute the cosine similarity between $\bar u_m(x)$ and the geometry-set prototype $\mu_i^m$, then combine modalities using Eq.~\eqref{eq:modality-fusion}. The calibration set is used exclusively to fit the routing scale.

\subsection{Routing Scale Calibration}
\label{sec:rsc}

Generation also depends on expert-weight allocation: excessive concentration amplifies matching errors, whereas diffuse weights dilute relevant experts. Following scalar temperature calibration~\cite{pmlr-v70-guo17a}, RSC learns a global scale from independent calibration samples to control soft-routing concentration.

For the eligible expert set $\mathcal A_t(x)$ at stage $t$, a nonnegative scale $\alpha$ controls concentration:
\begin{equation}
\begin{aligned}
q_j(x;\alpha)
&=\frac{\exp\{\alpha s_j(x)\}}
{\sum_{k\in\mathcal A_t(x)}\exp\{\alpha s_k(x)\}},\\
&\hspace{1em}j\in\mathcal A_t(x),\quad\alpha\geq0.
\end{aligned}
\label{eq:rsc-weights}
\end{equation}
All other experts receive zero weight. At $\alpha=0$, the distribution is uniform over eligible experts; larger scales concentrate more weight on experts with higher scores.

For calibration sample $x_n$, let $c_n$ be its source task and $n_i=|\mathcal C_i|$ be task $i$'s actual number of calibration samples. Write $\mathcal A_n=\mathcal A_t(x_n)$, $K_n=|\mathcal A_n|$, and $s_{nj}=s_j(x_n)$. We smooth source-task targets~\cite{Szegedy_2016_CVPR}. When multiple experts are eligible, the source expert receives most of the target mass, with the remainder distributed uniformly over the other eligible experts:
\begin{equation}
\begin{aligned}
\widetilde y_{n,c_n}&=\frac{n_{c_n}+1}{n_{c_n}+2},\\
\widetilde y_{nj}&=\frac{1}{(n_{c_n}+2)(K_n-1)},
\quad j\in\mathcal A_n\setminus\{c_n\}.
\end{aligned}
\label{eq:rsc-targets}
\end{equation}
If only one expert is eligible, it receives all target mass. Tasks receive equal weight, as do samples within each task, giving $w_n=1/(t n_{c_n})$. RSC minimizes soft-target cross-entropy on the calibration set:
\begin{equation}
\mathcal J_t(\alpha)=\sum_n w_n\Bigl[
\log\sum_{j\in\mathcal A_n}e^{\alpha s_{nj}}
-\alpha\sum_{j\in\mathcal A_n}\widetilde y_{nj}s_{nj}
\Bigr].
\label{eq:rsc-objective}
\end{equation}
Soft targets assign positive mass to alternative eligible experts. If any sample has unequal eligible scores, its target mean score is below the maximum and its loss grows as the scale tends to infinity. The optimum is therefore finite even if the source expert always ranks first; Supplement~B.5 gives details.

With scores fixed, write $q_n=q(x_n;\alpha)$. The gradient is the difference between predicted and target mean scores; the curvature is the predicted score variance:
\begin{equation}
\begin{aligned}
\mathcal J_t'(\alpha)
&=\sum_n w_n\Bigl(
\mathbb E_{q_n}[s_{nj}]
-\mathbb E_{\widetilde y_n}[s_{nj}]\Bigr),\\
\mathcal J_t''(\alpha)
&=\sum_n w_n\operatorname{Var}_{q_n}(s_{nj})\geq0.
\end{aligned}
\label{eq:rsc-derivatives}
\end{equation}
We solve this one-dimensional problem in FP64, starting from $\alpha=0$. Each Newton candidate is projected onto the nonnegative half-line, followed by backtracking along the projected direction until a descent condition is satisfied. If every sample has equal scores across its eligible experts, the scale is unidentifiable and routing assigns uniform weights within each sample's eligible set.

Calibration uses only frozen features, matching scores, and source task labels; identical features and matching metrics therefore yield the same scale for P1 and ECS. Before generation, Eq.~\eqref{eq:rsc-weights} computes weights once; Eq.~\eqref{eq:expert-mixture} combines LoRA updates in every adapted module with those weights fixed throughout generation. Supplement~B.6 gives the complete training and inference procedure.

\section{Experiments}
\label{sec:experiments}

\begin{table*}[t]
\centering
\normalsize
\setlength{\tabcolsep}{3pt}
\renewcommand{\arraystretch}{1.06}
\newcommand{\seedresult}[3]{\shortstack[r]{$#1{\scriptstyle\pm#2}$\\[-1pt]{\scriptsize\textcolor{red}{(#3)}}}}
\resizebox{0.9\textwidth}{!}{%
\begin{tabular*}{\textwidth}{@{\extracolsep{\fill}}lrrrrrrr@{}}
\toprule
& \multicolumn{4}{c}{Task-category $\mathcal{M}\uparrow$} & \multicolumn{3}{c}{Overall} \\
\cmidrule(lr){2-5}\cmidrule(lr){6-8}
Method & Classification & Captioning & MCQ & VQA & $\mathcal{M}\uparrow$ & $\mathcal G\uparrow$ & $\mathcal R\uparrow$ \\
\midrule
Multitask-S & \underline{74.19} & 48.66 & 68.16 & 43.59 & 53.45 & --- & --- \\
Multitask-M & \textbf{74.79} & 50.12 & 69.12 & 45.27 & 54.81 & --- & --- \\
Multitask-$P_{\mathrm{JR}}$ & 61.99 & \textbf{58.98} & 73.34 & 48.81 & 56.39 & 91.59 & 90.94 \\
\midrule
MoELoRA~\cite{NEURIPS2024_6a45500d} & 18.79 & 30.95 & 60.63 & 42.39 & 42.00 & --- & --- \\
ProgLoRA~\cite{yu-etal-2025-progressive} & 36.33 & 41.50 & 63.38 & 41.68 & 45.35 & --- & --- \\
HiDe-LLaVA~\cite{guo-etal-2025-hide} & 59.49 & 45.81 & 58.49 & 35.54 & 44.39 & 56.59 & 79.69 \\
SAME~\cite{pmlr-v306-xie26v} & 47.99 & 51.70 & 67.79 & 44.38 & 50.16 & 53.65 & 75.30 \\
DISCO~\cite{Guo_2025_ICCV} & 44.85 & 51.57 & 70.30 & 44.56 & 50.32 & 43.90 & 63.95 \\
\midrule
PureLoRA~\cite{yi2026flex} & 57.04 & 57.02 & 72.42 & 47.51 & 54.60 & 60.81 & 83.77 \\
PureLoRA+ (W+R) & \seedresult{66.66}{0.20}{+9.62} & \seedresult{58.53}{1.01}{+1.51} & \seedresult{73.81}{0.51}{+1.40} & \seedresult{48.74}{0.09}{+1.24} & \seedresult{57.11}{0.13}{+2.52} & 79.73 & 85.68 \\
\midrule
PureLoRA (3 ep.) & 62.51 & 58.01 & \underline{75.62} & \underline{50.54} & \underline{57.90} & 59.88 & 80.81 \\
PureLoRA+ & \seedresult{69.44}{0.29}{+6.93} & \seedresult{\underline{58.88}}{0.81}{+0.88} & \seedresult{\mathbf{76.77}}{0.34}{+1.15} & \seedresult{\mathbf{51.55}}{0.08}{+1.01} & \seedresult{\mathbf{59.80}}{0.06}{+1.90} & 79.73 & 85.68 \\
\bottomrule
\end{tabular*}
}
\caption{FLEX results (34 tasks; 5/2/7/20 per category). S/M train for one epoch; $P_{\mathrm{JR}}$ uses one-epoch experts. W+R denotes WPM+RSC; PureLoRA+ adds ECS. PureLoRA+ rows report mean$\pm$sample std. over three training seeds (42--44). Red parentheses: gains over the preceding PureLoRA row, before rounding. Bold/underline: best/second-best generation means.}
\label{tab:flex-main}
\end{table*}

\subsection{Experimental Setup}
\noindent\textbf{Benchmarks and metrics.}
We evaluate UCIT~\cite{guo-etal-2025-hide} (6 tasks), TriGap~\cite{pmlr-v306-xie26v} (10), and FLEX~\cite{yi2026flex} (34). FLEX is our main routing benchmark; shorter UCIT/TriGap sequences have near-saturated matching (full results in Supplement~C). We average official task scores without weighting to obtain $\mathcal M$. External-routing metrics are the task-averaged source-expert weight $\mathcal G$ and sample-weighted strict source-expert matching rate $\mathcal R$, both in percent.

\noindent\textbf{Implementation.}
Controlled models use LLaVA-1.5-7B~\cite{Liu_2024_CVPR} in PRISM~\cite{tang2026prismpluginreproducibleinfrastructure}, freezing the language backbone, vision encoder, and multimodal projector. FLEX experts adapt attention/FFN projections with rank-8 LoRA ($\kappa=2$). PureLoRA uses AdamW~\cite{loshchilov2019decoupledweightdecayregularization} (peak learning rate $2\times10^{-4}$; effective batch 16). The PureLoRA+ variants in Table~\ref{tab:flex-main} and the UCIT/TriGap training-seed comparisons use seeds 42--44; other experiments use 42. Frozen CLIP-L/14-336~\cite{pmlr-v139-radford21a} provides image/current-instruction routing features; decoding is deterministic. WPM and RSC share cached frozen features without raw replay; efficiency details appear in Supplement~F.

\subsection{Main Results on FLEX}
\label{sec:main-results}

\begin{figure}[t]
    \centering
    \includegraphics[width=\linewidth]{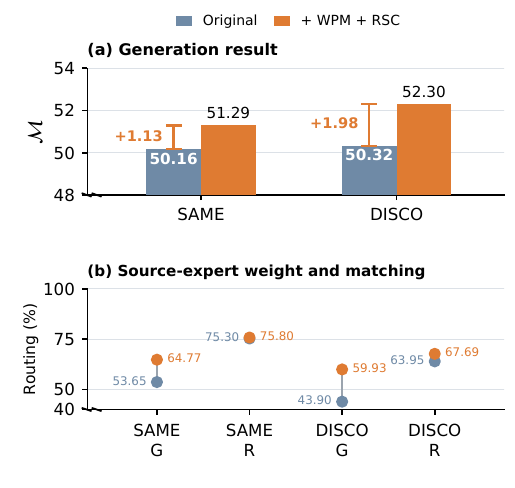}
    \caption{WPM+RSC transfers to SAME and DISCO. (a) $\mathcal M$ and gains; (b) $\mathcal G,\mathcal R$ (\%), with lines linking before/after results. Experts and native composition remain fixed.}
    \label{fig:method-transfer}
\end{figure}

Table~\ref{tab:flex-main} pairs W+R and full PureLoRA+ with one- and three-epoch PureLoRA, respectively, matching expert-training epochs and LoRA capacity. PureLoRA (54.60) exceeds MoELoRA (42.00) and ProgLoRA (45.35), approaching Multitask-M (54.81). W+R reaches $57.11\pm0.13$ (+2.52 over PureLoRA), exceeding all three full-data references. Full PureLoRA+ reaches $59.80\pm0.06$ (+1.90 over three-epoch PureLoRA's 57.90; +5.21 over one-epoch PureLoRA). It leads overall and in MCQ/VQA; Multitask-M leads classification and Multitask-$P_{\mathrm{JR}}$ captioning. Over three-epoch PureLoRA, gains are 6.93 points (classification), 0.88 (captioning), 1.15 (MCQ), and 1.01 (short-answer VQA), improving all categories beyond longer training.

Strict matching rises from 83.77\% to 85.68\%, and source-expert weight from 60.81\% to 79.73\%. Seed-42 ablations separate checkpoint selection from routing; training-seed statistics appear in Supplementary Table~\ref{tab:sup-flex-seeds}.

\subsection{Component Ablations}
\label{sec:component-ablation}
\begin{table}[t]
\centering
\small
\setlength{\tabcolsep}{2.5pt}
\renewcommand{\arraystretch}{1.12}
\begin{tabular*}{\linewidth}{@{\extracolsep{\fill}}lcccrrr@{}}
\toprule
Method & ECS & WPM & RSC & $\mathcal{M}\uparrow$ & $\mathcal{G}\uparrow$ & $\mathcal{R}\uparrow$ \\
\midrule
PureLoRA & -- & -- & -- & 54.60 & 60.81 & 83.77 \\
\quad + WPM & -- & $\checkmark$ & -- & 56.63 & 75.95 & 85.68 \\
\quad + RSC & -- & -- & $\checkmark$ & 56.10 & 74.32 & 83.77 \\
\quad + WPM + RSC & -- & $\checkmark$ & $\checkmark$ & 56.98 & 79.73 & 85.68 \\
\midrule
PureLoRA (3 ep.) & -- & -- & -- & 57.90 & 59.88 & 80.81 \\
\quad + ECS & $\checkmark$ & -- & -- & 58.10 & 59.88 & 80.81 \\
\quad + ECS + WPM & $\checkmark$ & $\checkmark$ & -- & 59.42 & 75.95 & 85.68 \\
\quad + ECS + RSC & $\checkmark$ & -- & $\checkmark$ & 58.89 & 71.18 & 80.81 \\
PureLoRA+ & $\checkmark$ & $\checkmark$ & $\checkmark$ & \textbf{59.85} & 79.73 & 85.68 \\
\bottomrule
\end{tabular*}
\caption{FLEX ablations. Upper: routing components with one-epoch experts. Lower: uniform three-epoch experts versus ECS and its combinations. Component variants use the ECS split and their own prototypes; $\alpha=28$ without RSC. Metrics follow Sec.~6.1.}
\label{tab:component-ablation}
\end{table}

Table~\ref{tab:component-ablation} separates one-epoch routing (upper) from ECS and its routing combinations (lower), using variant-specific prototypes and scales.

With one-epoch experts, WPM and RSC score 56.63 and 56.10; combining them reaches 56.98 and improves both routing metrics.

Against uniformly retained third-epoch experts, ECS raises $\mathcal M$ from 57.90 to 58.10 with identical routing weights and unchanged $\mathcal G,\mathcal R$, isolating task-specific checkpoint selection from longer training. On the selected pool, adding WPM or RSC reaches 59.42 or 58.89; combining both reaches 59.85, exceeding the stronger pair by 0.43 points.

With identical WPM+RSC weights, one-epoch and ECS-selected experts score 56.98 and 59.85. Training and selection improve expert capabilities; WPM and RSC improve their composition.

\subsection{Expert Capability and Retrieval}
\label{sec:expert-retrieval}
\begin{table}[t]
\centering
\small
\setlength{\tabcolsep}{2.5pt}
\renewcommand{\arraystretch}{1.10}
\begin{tabular*}{\linewidth}{@{\extracolsep{\fill}}lcrrrrr@{}}
\toprule
\multicolumn{7}{@{}l}{\textit{(a) Cross-benchmark comparison}}\\
Benchmark & Epoch & $S$ & $M$ & $P$ & $P$: $\mathcal G$ & $P$: $\mathcal R$\\
\midrule
UCIT & 1 & 68.08 & 71.52 & \textbf{76.20} & 94.65 & 99.75\\
     & 3 & 78.33 & 79.24 & \textbf{80.41} & 93.57 & 99.79\\
\addlinespace[2pt]
TriGap & 1 & 47.10 & 46.03 & \textbf{49.08} & 95.35 & 99.02\\
       & 3 & 52.48 & 52.88 & \textbf{53.73} & 95.35 & 99.02\\
\addlinespace[2pt]
FLEX & 1 & 53.45 & \textbf{54.81} & 54.60 & 60.81 & 83.77\\
     & 3 & 58.37 & \textbf{60.93} & 57.90 & 59.88 & 80.81\\
\bottomrule
\end{tabular*}
\vspace{4pt}
\begin{tabular*}{\linewidth}{@{\extracolsep{\fill}}ccc@{}}
\toprule
\multicolumn{3}{@{}l}{\textit{(b) Fixed-expert retrieval: accuracy (\%)}}\\
$P$: NCM$\times$28 & $P$: source expert & $M$: native\\
\midrule
60.63 & \textbf{85.94} & 80.94\\
\bottomrule
\end{tabular*}
\caption{(a) Full-test $\mathcal M$ after one/three epochs with matched LoRA budgets; one-epoch FLEX P uses the standard PureLoRA baseline. P's NCM$\times$28 $\mathcal G,\mathcal R$ (\%). Expert rank: UCIT 16, otherwise 8. (b) Three-epoch ImageNet accuracy on shared inputs (5 subtasks $\times$ 64); P paths share expert weights.}
\label{tab:expert-retrieval}
\end{table}

P leads on UCIT/TriGap at both training budgets (Table~\ref{tab:expert-retrieval}a). On FLEX, M and P are nearly tied after one epoch (54.81 versus 54.60), whereas M leads by 3.02 points after three (60.93 versus 57.90). Longer training strengthens the joint reference on FLEX.

We examine a third factor behind P's advantage: reliable expert retrieval. Parameter isolation protects learned adaptations, but shifts the burden to retrieving them from an expanding expert pool. Freezing preserves an expert's parameters; successful inference still requires retrieving it and assigning it appropriate weight.

FLEX~\cite{yi2026flex} attributes easy routing on UCIT/TriGap to short sequences and textual fingerprints---instruction patterns that reveal dataset identity without visual understanding. Source matching around 99\% and source-expert weights above 93\% at both budgets let P benefit from isolated training with few selection errors. FLEX weakens these cues and includes more confusable tasks. Joint training learns across these tasks, whereas P must retrieve the appropriate independent expert. This trade-off supports joint training as a strong reference for long, overlapping task streams closer to practice.

On the same ImageNet inputs, keeping P's experts fixed and selecting the known source expert raises accuracy above M (Table~\ref{tab:expert-retrieval}b), revealing capabilities not fully exploited by NCM. Near-saturated identification and concentrated weights leave little routing headroom on UCIT/TriGap, whereas FLEX exposes both matching and allocation errors. We therefore evaluate routing primarily on FLEX and retain UCIT/TriGap as near-saturated references.

\subsection{Generalization to Other Methods}
\label{sec:method-transfer}

We apply WPM+RSC to SAME and DISCO on FLEX using PureLoRA+'s feature-buffer budget and calibration objective. Trained experts and native composition remain fixed; we evaluate full-test generation and external-routing $\mathcal G$ and $\mathcal R$.

Figure~\ref{fig:method-transfer} shows $\mathcal M$ gains of 1.13 for SAME ($50.16\to51.29$) and 1.98 for DISCO ($50.32\to52.30$), with both routing metrics improving. SAME gains 11.12 percentage points in $\mathcal G$ and 0.50 in $\mathcal R$, highlighting weight allocation alongside expert selection. Matching accuracy measures the top-ranked expert, whereas generation depends on the full weight distribution. Without expert retraining, these gains indicate WPM and RSC's reusability for prototype-guided soft expert composition beyond PureLoRA.

\section{Conclusion}
\label{sec:conclusion}

We revisit joint training as a performance reference for MCIT and demonstrate the value of learning task adaptations separately and composing experts at inference.
Update interventions and training trajectories reveal cross-task interference and asynchronous learning progress as two costs of joint optimization.
Building on these findings, PureLoRA+ improves expert retention and composition through checkpoint selection, covariance-based prototype matching, and routing scale calibration.
Routing gains are largest on FLEX, while UCIT and TriGap show near-saturated matching; transfer to SAME and DISCO demonstrates that the routing components also benefit other methods with little additional computation or storage.

\noindent\textbf{Limitations.}
Retaining one expert per task increases storage as the task stream grows, and the matching metric and routing scale are shared across inputs.
Future work will explore compact expert pools and input-adaptive composition for longer, more heterogeneous task streams.

\clearpage
\section*{LLM Usage Statement}

OpenAI Codex assisted with literature review, research and experiment workflows, code development, and manuscript preparation. The authors take full responsibility for all content in this manuscript.

{
\small
\bibliographystyle{ieeenat_fullname_arxiv}
\bibliography{main}
}
\clearpage
\appendix
\setcounter{section}{0}
\setcounter{equation}{0}
\setcounter{table}{0}
\setcounter{figure}{0}
\setcounter{algorithm}{0}
\renewcommand{\theequation}{A\arabic{equation}}
\renewcommand{\thetable}{S\arabic{table}}
\renewcommand{\thefigure}{S\arabic{figure}}
\renewcommand{\thealgorithm}{S\arabic{algorithm}}
\renewcommand{\theHequation}{supp.\arabic{equation}}
\renewcommand{\theHtable}{supp.\arabic{table}}
\renewcommand{\theHfigure}{supp.\arabic{figure}}
\twocolumn[{\centering\Large\bfseries Supplementary Material\par\vspace{1em}}]
\raggedbottom
\section{Experimental Setup}
\label{supp:supervision}

\subsection{Benchmarks and Task Catalogs}

\subsubsection{UCIT}
UCIT~\cite{guo-etal-2025-hide} contains six tasks, presented in the order ImageNet-R, ArxivQA, Vizcap, IconQA, CLEVR~\cite{Johnson_2017_CVPR}, and Flickr30k. Each task has 3,000 test inputs, giving 18,000 in total. Vizcap and Flickr30k use their official aggregate captioning score; the other four tasks use accuracy.

\subsubsection{TriGap}
TriGap~\cite{pmlr-v306-xie26v} contains ten tasks in the order PMCVQA, DocVQA~\cite{Mathew_2021_WACV}, ChartQA~\cite{masry-etal-2022-chartqa}, IconQA, InfographicVQA, ArxivQA, Roadside, ChemVQA, FloodNetVQA, and CLEVR. Its 30,483 test inputs include 5,349 DocVQA, 2,500 ChartQA, 2,801 InfographicVQA, 1,833 FloodNetVQA, and 3,000 for each remaining task. DocVQA and InfographicVQA use ANLS~\cite{Mathew_2021_WACV}; the remaining tasks use accuracy. TriGap uses its original question-ID scoring protocol throughout.

\subsubsection{FLEX}
FLEX~\cite{yi2026flex} contains 34 tasks and 85,037 test inputs: five classification, two captioning, seven multiple-choice, and twenty short-answer VQA tasks. Table~\ref{tab:sup-flex-task-results} lists all tasks by category. Classification splits ImageNet-1K into five class-disjoint 200-class tasks. Answer-format instructions are shared within categories, so the outer response format alone does not uniquely identify an expert. Official task scorers are used for all benchmarks.

\subsection{Supervision and Evaluation Metrics}
We consider $T$ tasks with training sets $\mathcal D_i$. Each example contains an input $x=(I,Q)$ and an answer $y=(y_1,\ldots,y_{L_y})$, where $I$ is an image, $Q$ contains the current instruction and available conversation history, and $L_y$ is the number of supervised answer tokens. After task $t$, evaluation covers tasks $1,\ldots,t$ without providing task identities. Continual training accesses the current task's data; joint training accesses every task's training set.

For frozen pretrained parameters $\Theta_0$ and LoRA parameters $\Theta$, P/M training uses the per-QA answer loss
\begin{equation}
\ell(x,y;\Theta)=-\frac1{L_y}\sum_{k=1}^{L_y}
\log p_{\Theta_0,\Theta}(y_k\mid x,y_{<k}).
\label{eq:sup-answer}
\end{equation}
The loss averages valid answer tokens within each QA unit. Images and input text condition generation; input positions and padding are excluded from supervision. In expanded multi-turn examples, preceding turns provide context and only the current answer is supervised. For models with trainable routers, their parameters are also included in the loss arguments.

Generated answers are scored with each task's official metric. At the end of the sequence, the task-balanced mean is
\begin{equation}
\mathcal{M}=\frac1T\sum_{i=1}^{T}\operatorname{Score}_i.
\label{eq:sup-macro}
\end{equation}

\subsection{Data Splits and Adaptation Budgets}
Table~\ref{tab:sup-data} reports the fitting and validation sizes used for ECS, together with rank-8 adaptation budgets. Each validation partition is created once and shared by all candidate checkpoints. Geometry and calibration samples are drawn from the fitting partition, without further reducing the examples used to train the expert.

\begin{table}[t]
\centering
\small
\caption{ECS data splits and rank-8 LoRA budgets. Fitting counts are measured after validation splitting. Panel (b) counts A/B parameters over the same adapted modules; each expert has rank 8.}
\label{tab:sup-data}
\begin{subtable}{\linewidth}
\centering
\caption{Task counts and QA units.}
\setlength{\tabcolsep}{3pt}
\begin{tabular}{@{}lrrrr@{}}
\toprule
Benchmark & Tasks & Fitting & Validation & Test\\
\midrule
UCIT & 6 & 209,032 & 3,073 & 18,000\\
TriGap & 10 & 190,731 & 5,137 & 30,483\\
FLEX & 34 & 575,778 & 15,874 & 85,037\\
\bottomrule
\end{tabular}
\end{subtable}
\par\medskip
\begin{subtable}{\linewidth}
\centering
\caption{Equivalent adaptation budgets.}
\setlength{\tabcolsep}{4pt}
\begin{tabular}{@{}lrrr@{}}
\toprule
Benchmark & Experts & S rank & A/B parameters\\
\midrule
UCIT & 6 & 48 & 119,930,880\\
TriGap & 10 & 80 & 199,884,800\\
FLEX & 34 & 272 & 679,608,320\\
\bottomrule
\end{tabular}
\end{subtable}
\end{table}

After excluding images overlapping with the test set, the available QA counts are 212,105, 195,868, and 591,652 for UCIT, TriGap, and FLEX. Their validation fractions are 1.449\%, 2.623\%, and 2.683\%. MathVista uses 64 validation and 436 fitting QAs (12.8\% validation). AI2D uses 193 validation and 1,733 fitting QAs, and VQARAD uses 180 and 1,612. TriGap's FloodNetVQA uses 518 validation and 5,380 fitting QAs, with 123 validation image groups.

\subsection{Training and Routing Details}
\label{supp:implementation}

We use LLaVA-1.5-7B~\cite{Liu_2024_CVPR} and freeze the language backbone, vision encoder, and multimodal projector. LoRA~\cite{hu2022lora} adapts the Q, K, V, and O projections of each attention block and the gate, up, and down projections of each FFN. These 224 linear modules contain 19,988,480 A/B parameters per rank-8 expert, with scaling $\kappa=2$.

P/M use a peak learning rate of $2\times10^{-4}$. S uses $2\times10^{-4}$ on UCIT and $5\times10^{-5}$ on TriGap and FLEX. With a peak learning rate of $2\times10^{-4}$, the TriGap and FLEX S baselines collapsed during training; reducing it to $5\times10^{-5}$ restored stable training.

TriGap and FLEX S and UCIT S3 use the same mean of per-QA answer-token losses as P/M. UCIT S1 uses cross-entropy averaged over all valid assistant tokens within each training microbatch.

P/M use AdamW~\cite{loshchilov2019decoupledweightdecayregularization}. P/M and FLEX S warm up for 0.03 epoch and follow a three-epoch cosine schedule to $2\times10^{-5}$. UCIT S1 warms up over 3\% of its schedule; UCIT S3 follows the P/M three-epoch schedule. TriGap S3 continues S1 with a restarted Adam state. S uses rank $T\times r$; M and P use $T$ rank-$r$ experts. Base comparisons use seed 42, with seeds 43--44 added for our FLEX variants.

Diagnostic experiments specify their expert rank in Section~\ref{supp:interference}.

UCIT and TriGap use BF16 generation. FLEX S/M/P evaluations use FP32; the standard one-epoch PureLoRA baseline uses the full-training expert pool and BF16 generation.

For ECS, the validation partition is fixed before training and shared by all candidate states. Candidates generate answers deterministically through the current task's expert and are scored by that task's official metric. UCIT and TriGap evaluate epochs $\{1,2,3,3.5\}$; FLEX evaluates $\{1,2,3\}$. Ties prefer earlier candidates on UCIT and TriGap. On FLEX, exact ties prefer epoch 3, then the earlier remaining candidate. P3 and ECS share their training/validation split.

Image matching uses the projected CLIP~\cite{pmlr-v139-radford21a} image representation, and question matching uses the pooled CLIP text representation; both have 768 dimensions. Text matching encodes the current question and its options within the encoder's 77-token limit. Standard NCM$\times$28~\cite{yi2026flex} uses all expert-training features to form task means. PureLoRA+ retains group-disjoint geometry and calibration features. FLEX stores 34,228 feature pairs: 33 tasks contribute 512 geometry and 512 calibration samples each, while MathVista contributes 217 and 219. UCIT and TriGap retain 6,144 and 10,240 feature pairs. Fixed-epoch and ECS evaluations with identical matching geometry and calibration states use the same routing weights.

\subsection{Input and Answer Formats}
The generation model receives the task instruction, available image, and conversation context. Classification requests a class name; multiple-choice QA requests an option letter; short-answer VQA requests a word, phrase, or number; captioning requests a concise description. For example, classification uses ``What is the object in the image? Answer the question using a single word or phrase.'' Multiple-choice inputs retain the question and options.

The external router encodes the available image and current question, including options, while excluding historical and target answers. Modality masks follow the original input record; pipeline-inserted blank images are excluded from visual matching. Each instruction produces one weight vector, fixed across adapted layers and generated tokens.

\FloatBarrier

\section{Method and Implementation Details}
\label{supp:definitions}

\subsection{Adaptation and Training Objectives}
At adapted linear module $\ell$, expert $i$ modifies the frozen weight $W_{0,\ell}$ through
\begin{equation}
\begin{aligned}
\Delta W_{\ell,i}&=\kappa B_{\ell,i}A_{\ell,i},\\
A_{\ell,i}&\in\mathbb R^{r\times d_{\mathrm{in},\ell}},\quad
B_{\ell,i}\in\mathbb R^{d_{\mathrm{out},\ell}\times r},
\end{aligned}
\label{eq:sup-lora}
\end{equation}
where $r$ is the rank and $\kappa$ is the LoRA scale~\cite{hu2022lora}. The input and output at token position $u$ are $h_{\ell,u}$ and $h'_{\ell,u}$.

S jointly trains one rank-$(T\times r)$ LoRA on all tasks:
\begin{equation}
h'_{\ell,u}=W_{0,\ell}h_{\ell,u}+\kappa B^S_\ell A^S_\ell h_{\ell,u}.
\label{eq:sup-shared}
\end{equation}
Writing its parameters as $\Theta^S$ and $\mathcal D=\bigcup_{i=1}^{T}\mathcal D_i$, its objective is
\begin{equation}
\min_{\Theta^S}\;\mathcal L_S(\mathcal D;\Theta^S).
\label{eq:sup-shared-objective}
\end{equation}
Here $\mathcal L_S$ uses the loss reduction specified in Section~\ref{supp:implementation}.

M organizes the adaptation into $T$ rank-$r$ experts. Every module has a trainable linear router that reads its intermediate token feature:
\begin{equation}
\begin{aligned}
q^M_{\ell,u}&=\operatorname{softmax}\bigl(g_{\psi_\ell}(h_{\ell,u})\bigr),\\
h'_{\ell,u}&=W_{0,\ell}h_{\ell,u}
+\kappa\sum_{i=1}^{T}q^M_{\ell,u,i}B_{\ell,i}A_{\ell,i}h_{\ell,u}.
\end{aligned}
\label{eq:sup-mixture}
\end{equation}
Let $\Theta=\{A_{\ell,i},B_{\ell,i}\}_{\ell,i}$ and $\psi=\{\psi_\ell\}_\ell$. M jointly optimizes experts and routers with the same answer loss:
\begin{equation}
\min_{\Theta,\psi}\;\frac1{|\mathcal D|}\sum_{(x,y)\in\mathcal D}
\ell(x,y;\Theta,\psi).
\label{eq:sup-joint-objective}
\end{equation}
An update on one task changes the experts and routers it uses and can therefore affect the computation shared with other tasks.

P independently trains rank-$r$ expert $\Theta_i$ on task $i$, updating only that expert:
\begin{equation}
\begin{aligned}
\min_{\Theta_i}\;&\frac1{|\mathcal D_i|}
\sum_{(x,y)\in\mathcal D_i}\ell(x,y;\Theta_i),\\
&i=1,\ldots,T.
\end{aligned}
\label{eq:sup-independent-objective}
\end{equation}
Each expert trains along its own single-expert path. Input-dependent composition is introduced at inference. P1 and P3 denote pools independently trained for one and three epochs; M1 and M3 denote corresponding joint training epochs.

\subsection{NCM and Input-Level Soft Composition}
Let $\phi_m(x)\in\mathbb R^{d_m}$ be frozen features for modality $m\in\{I,Q\}$. Text matching encodes the current instruction and excludes historical answers. Features and mean task prototypes are~\cite{mensink:hal-00817211,yi2026flex}
\begin{equation}
\begin{aligned}
u_m(x)&=\frac{\phi_m(x)}{\|\phi_m(x)\|_2},\\
\nu_i^m&=\frac1{|\mathcal D_i^m|}\sum_{x\in\mathcal D_i^m}u_m(x),
\end{aligned}
\label{eq:sup-prototype}
\end{equation}
where $\mathcal D_i^m$ contains task $i$'s training inputs with that modality. When both modalities are available,
\begin{equation}
s_i^{\mathrm{NCM}}(x)=\tfrac12\left[
\frac{u_I(x)^\top\nu_i^I}{\|\nu_i^I\|_2}
+\frac{u_Q(x)^\top\nu_i^Q}{\|\nu_i^Q\|_2}\right].
\label{eq:sup-ncm-score}
\end{equation}
Missing modalities are excluded from the average. P uses the default routing scale $\alpha=28$:
\begin{equation}
q_i^P(x)=\frac{\exp\{28s_i^{\mathrm{NCM}}(x)\}}
{\sum_{j=1}^{t}\exp\{28s_j^{\mathrm{NCM}}(x)\}},\quad i\leq t.
\label{eq:sup-ncm-weight}
\end{equation}
The weights are computed once before generation and remain fixed across all adapted modules and generated tokens:
\begin{equation}
h'_{\ell,u}=W_{0,\ell}h_{\ell,u}
+\kappa\sum_{i=1}^{t}q_i^P(x)B_{\ell,i}A_{\ell,i}h_{\ell,u}.
\label{eq:sup-expert-path}
\end{equation}
M routes from intermediate features at each module and token; P computes one input-level weight vector for the entire generation.

\subsection{Joint Hard Routing}
We freeze the independently trained experts and train an input-level hard router on all task training sets. Its input $z(x)$ concatenates frozen image and current-instruction features and modality-validity indicators. Source tasks provide classifier labels, and a linear classifier minimizes task-balanced cross-entropy:
\begin{equation}
\begin{aligned}
\pi_\gamma(x)&=\operatorname{softmax}(W_gz(x)+b_g),\\
\min_\gamma\;&-\frac1t\sum_{i=1}^{t}\frac1{|\mathcal D_i|}
\sum_{x\in\mathcal D_i}\log\pi_{\gamma,i}(x),
\end{aligned}
\label{eq:sup-jr-objective}
\end{equation}
where $\gamma=(W_g,b_g)$. The highest-probability expert is selected once and used throughout generation:
\begin{equation}
\begin{aligned}
\widehat i(x)&=\arg\max_{i\leq t}\pi_{\gamma,i}(x),\\
q_i^{\mathrm{JR}}(x)&=\mathbf1[i=\widehat i(x)].
\end{aligned}
\label{eq:sup-jr-selection}
\end{equation}
Like S and M, $P_{\mathrm{JR}}$ accesses all training data, providing a full-data learned-routing reference for a fixed independent expert pool. NCM hard routing instead selects $\arg\max_i s_i^{\mathrm{NCM}}(x)$. NCM soft versus hard routing compares composition under identical scores; NCM hard routing versus $P_{\mathrm{JR}}$ compares matching rules under hard selection.

\subsection{Parameter Counts and Representational Relation}
S has rank $T\times r$, whereas M and P each contain $T$ rank-$r$ experts. Over identical adapted modules, their A/B parameter counts are
\begin{equation}
N_{\mathrm{AB}}=(T\times r)\sum_\ell
\bigl(d_{\mathrm{in},\ell}+d_{\mathrm{out},\ell}\bigr).
\label{eq:sup-budget}
\end{equation}
This budget counts adaptation factors; M additionally learns router parameters. S to M compares a shared adapter with expert mixtures; M to P compares joint with independent learning.

M can represent every adaptation update of S. Partition S's factors along the rank dimension:
\begin{equation}
\begin{aligned}
B_\ell^S&=[B_{\ell,1}^S,\ldots,B_{\ell,T}^S],\\
A_\ell^S&=\begin{bmatrix}A_{\ell,1}^S\\\vdots\\A_{\ell,T}^S\end{bmatrix},\\
B_\ell^SA_\ell^S&=\sum_{i=1}^{T}B_{\ell,i}^SA_{\ell,i}^S.
\end{aligned}
\label{eq:sup-rank-blocks}
\end{equation}
Equal router logits produce $q^M_{\ell,u,i}=1/T$. Set $B_{\ell,i}^M=TB_{\ell,i}^S$ and $A_{\ell,i}^M=A_{\ell,i}^S$. Then
\begin{equation}
\begin{aligned}
\kappa\sum_{i=1}^{T}q^M_{\ell,u,i}B_{\ell,i}^MA_{\ell,i}^M
&=\kappa\sum_{i=1}^{T}B_{\ell,i}^SA_{\ell,i}^S\\
&=\kappa B_\ell^SA_\ell^S.
\end{aligned}
\label{eq:sup-containment}
\end{equation}
The construction holds for every module and token, so M represents S's adaptation function while allowing more flexible input-dependent routing.

\subsection{Matching Geometry and Scale Calibration}
\label{supp:calibration}

\subsubsection{The Transformed Cosine Metric}

Write $a_m(x)=\bar u_m(x)-c_m$ and $d_i^m=\mu_i^m-c_m$. The main method applies $W_m=\widehat\Sigma_m^{-1/2}$ to both vectors~\cite{hatch06_interspeech,5484583}. Since $W_m^\top W_m=\widehat\Sigma_m^{-1}$, their transformed cosine equals
\begin{equation}
s_i^m(x)=\frac{a_m^\top\widehat\Sigma_m^{-1}d_i^m}
{\sqrt{a_m^\top\widehat\Sigma_m^{-1}a_m}
\sqrt{(d_i^m)^\top\widehat\Sigma_m^{-1}d_i^m}},
\label{eq:sup-inverse-metric}
\end{equation}
where $a_m$ abbreviates $a_m(x)$. Each eigen-direction receives the inverse of the corresponding shrinkage-covariance eigenvalue. Directions with higher within-task variation receive less weight. The denominator normalizes input and prototype lengths under the same metric.

\subsubsection{Soft Targets Yield a Finite Optimal Scale}

Using the main calibration objective $\mathcal J_t$, sample weights $w_n$, eligible sets $\mathcal A_n$, and scores $s_{nj}$, the large-scale log-sum-exp limit gives
\begin{equation}
\begin{aligned}
\lim_{\alpha\to\infty}\frac{\mathcal J_t(\alpha)}{\alpha}
=\sum_n w_n\Bigl[&\max_{j\in\mathcal A_n}s_{nj}\\
&-\sum_{j\in\mathcal A_n}\widetilde y_{nj}s_{nj}\Bigr].
\end{aligned}
\label{eq:sup-finite-scale}
\end{equation}
The soft targets~\cite{Szegedy_2016_CVPR} assign positive mass to every eligible expert. If at least one sample has unequal eligible scores, its target mean is strictly below its maximum. The right-hand side of Eq.~\eqref{eq:sup-finite-scale} is then positive, so the objective grows as $\alpha\to\infty$. Continuity yields a finite minimizer over the nonnegative half-line. If every sample has equal eligible scores, its routing weights remain uniform over its eligible experts.

\subsection{Complete Training and Inference Procedure}
\label{supp:pipeline}

Algorithm~\ref{alg:purelora-plus} gives the training and inference procedure. The stage state contains the frozen expert pool $\mathcal P_t$, geometry and calibration caches $\mathcal B_t^G,\mathcal B_t^C$, matching geometry $\mathcal H_t$, and scale $\alpha_t$~\cite{pmlr-v70-guo17a}. The first task uses its sole expert directly; subsequent stages fit WPM and RSC from the accumulated feature caches.

\begin{algorithm}[H]
\caption{PureLoRA+}
\label{alg:purelora-plus}
\small
\begin{algorithmic}[1]
\REQUIRE $\Theta_0,\{\mathcal D_t,\mathcal E_t\}_{t=1}^T$
\ENSURE Stage state $\mathcal R_t=(\mathcal P_t,\mathcal B_t^G,\mathcal B_t^C,\mathcal H_t,\alpha_t)$
\STATE $\mathcal P_0=\mathcal B_0^G=\mathcal B_0^C=\varnothing$
\FOR{$t=1,\ldots,T$}
  \STATE \textbf{ECS: select and freeze the task expert}
  \STATE $(\mathcal D_t^{\mathrm{fit}},\mathcal V_t)\gets\operatorname{GroupSplit}(\mathcal D_t)$
  \STATE $\{\Theta_t^{(e)}\}_{e\in\mathcal E_t}\gets\operatorname{TrainExpert}(\Theta_0,\mathcal D_t^{\mathrm{fit}};\mathcal E_t)$
  \STATE $e_t^\star\in\arg\max_{e\in\mathcal E_t}\widehat S_t(e)$ \hfill [\eqref{eq:ecs-score}--\eqref{eq:ecs-select}]
  \STATE $\Theta_t^\star\gets\operatorname{Freeze}(\Theta_t^{(e_t^\star)})$; $\mathcal P_t\gets\mathcal P_{t-1}\cup\{(t,\Theta_t^\star)\}$
  \STATE \textbf{WPM: update prototypes and matching geometry}
  \STATE $(\mathcal G_t,\mathcal C_t)\gets\operatorname{GroupSample}(\mathcal D_t^{\mathrm{fit}};512,512)$
  \STATE $\mathcal B_t^G\gets\mathcal B_{t-1}^G\cup\operatorname{Encode}(\mathcal G_t;t)$
  \STATE $\mathcal B_t^C\gets\mathcal B_{t-1}^C\cup\operatorname{Encode}(\mathcal C_t;t)$
  \IF{$t=1$}
    \STATE $\mathcal H_t\gets\varnothing$; $\alpha_t\gets0$; save $\mathcal R_t$.
    \STATE Release raw data and temporary states; \textbf{continue}.
  \ENDIF
  \STATE $\mathcal H_t\gets\operatorname{FitWPM}(\mathcal B_t^G)$ \hfill [\eqref{eq:wpm-means}--\eqref{eq:wpm-features}]
  \STATE \textbf{RSC: calibrate expert-weight concentration}
  \STATE $(\{s_{nj}\},\{\mathcal A_n\})\gets\operatorname{Score}(\mathcal B_t^C;\mathcal H_t,\mathcal P_t)$
  \STATE $\alpha_t\gets\arg\min_{\alpha\geq0}\mathcal J_t(\alpha)$ \hfill [\eqref{eq:rsc-objective}--\eqref{eq:rsc-derivatives}]
  \STATE Save $\mathcal R_t$; release raw task data and temporary states.
\ENDFOR
\STATE \textbf{Infer:} read $x,\mathcal R_t$.
\IF{$|\mathcal P_t|=1$}
  \STATE Return $\operatorname{Decode}(\Theta_0,\mathcal P_t,(1),x)$.
\ENDIF
\STATE $z\gets\operatorname{Encode}(\{x\})$.
\STATE $(\{s_j(x)\},\mathcal A_t(x))\gets\operatorname{Score}(z;\mathcal H_t,\mathcal P_t)$
\STATE $q(x)\gets\mathbf0_t$
\STATE $q_{\mathcal A_t(x)}(x)\gets\operatorname{softmax}(\{\alpha_t s_j(x)\}_{j\in\mathcal A_t(x)})$
\STATE Return $\operatorname{Decode}(\Theta_0,\mathcal P_t,q(x),x)$.
\end{algorithmic}
\end{algorithm}

\FloatBarrier

\section{Additional Performance Results}
\label{supp:smp}

\subsection{Complete S/M/P Comparisons}
\begin{table}[t]
\centering
\small
\setlength{\tabcolsep}{3pt}
\begin{tabular}{@{}lrrrrr@{}}
\toprule
Benchmark & Epochs & $r$ & S & M & P\\
\midrule
UCIT & 1 & 8 & 72.553 & 73.492 & 75.118\\
TriGap & 1 & 8 & 47.103 & 46.025 & 49.077\\
FLEX & 1 & 8 & 53.447 & 54.805 & 54.596\\
\midrule
UCIT & 3 & 8 & 78.705 & 79.367 & 80.867\\
TriGap & 3 & 8 & 52.477 & 52.884 & 53.732\\
FLEX & 3 & 8 & 58.375 & 60.926 & 57.903\\
\bottomrule
\end{tabular}
\caption{S/M/P generation scores with rank-8 experts. Each row matches the LoRA A/B budget: M and P have $T$ rank-$r$ experts, and S has rank $T\times r$. P uses NCM$\times$28. FLEX P1 is the standard full-training baseline; S/M use the fitting split. The three-epoch UCIT S/M comparison uses P's seed-42 initialization and fitting split, batch size 16, zero dropout, and per-QA answer loss.}
\label{tab:sup-smp}
\end{table}

At one epoch, P exceeds M by 1.627 points on UCIT and 3.052 on TriGap, while FLEX M exceeds P by 0.209 points (Table~\ref{tab:sup-smp}). At three epochs, P retains an advantage over M on UCIT and TriGap, while FLEX M reaches 60.926 and exceeds P by 3.023 points. Joint optimization gains substantially from additional training on FLEX.

\subsection{Results on UCIT and TriGap}
\begin{table*}[t]
\centering
\footnotesize
\caption{Full UCIT results with rank-8 experts (single-LoRA $S_1$ has rank 48). Each task has 3,000 test examples. Vizcap and Flickr30k use the native caption Average; the other tasks use Accuracy. $P_1$ and $P_3$ use NCM with $\alpha=28$ unless stated; PureLoRA+ uses ECS-selected expert states. $\mathcal G$ is the task-averaged source-expert weight and $\mathcal R$ the sample-weighted strict source-expert matching rate (\%). Dashes indicate methods without task-specific expert assignments.}
\label{tab:supp_ucit_full_rank8}
\setlength{\tabcolsep}{3pt}
\begin{tabular*}{\textwidth}{@{\extracolsep{\fill}}lrrrrrrrrr@{}}
\toprule
Method & ImageNet-R & ArxivQA & Vizcap & IconQA & CLEVR & Flickr30k & $\mathcal M\uparrow$ & $\mathcal G\uparrow$ & $\mathcal R\uparrow$ \\
\midrule
$S_1$ & 88.60 & 93.07 & 60.49 & 73.73 & 63.87 & 55.56 & 72.553 & -- & -- \\
$M_1$ & 87.60 & 93.20 & 60.70 & 76.50 & 65.07 & 57.88 & 73.492 & -- & -- \\
PureLoRA ($P_1$) & 88.57 & 93.77 & 59.67 & 81.70 & 68.37 & 58.63 & 75.118 & 93.57 & 99.79 \\
$P_1$ + WPM+RSC & 88.60 & 93.70 & 61.86 & 81.63 & 68.10 & 58.65 & 75.423 & 98.67 & 99.94 \\
$P_3$ & 91.40 & 94.20 & 63.75 & 93.37 & 85.03 & 57.45 & 80.867 & 93.57 & 99.79 \\
PureLoRA+ & 91.47 & 94.23 & 63.15 & 93.57 & 85.00 & 58.58 & 81.000 & 98.67 & 99.94 \\
\bottomrule
\end{tabular*}
\end{table*}

\begin{table*}[t]
\centering
\footnotesize
\caption{Full TriGap results with rank-8 experts (single-LoRA $S_1$ has rank 80). DocVQA and InfographicVQA use ANLS; the remaining tasks use Accuracy. $P_1$ and $P_3$ use NCM with $\alpha=28$ unless stated. PureLoRA+ uses ECS-selected expert states. $\mathcal G$ is the task-averaged source-expert weight and $\mathcal R$ the sample-weighted strict source-expert matching rate (\%). Dashes indicate methods without task-specific expert assignments.}
\label{tab:supp_trigap_full_rank8}
\setlength{\tabcolsep}{2pt}
\begin{tabular*}{\textwidth}{@{\extracolsep{\fill}}lrrrrrrrrrrrrr@{}}
\toprule
Method & PMC & Doc & Chart & Icon & Info & Arxiv & Road & Chem & Flood & CLEVR & $\mathcal M\uparrow$ & $\mathcal G\uparrow$ & $\mathcal R\uparrow$ \\
\midrule
$S_1$ & 44.30 & 45.61 & 21.04 & 66.13 & 39.88 & 93.93 & 13.10 & 24.83 & 82.54 & 39.67 & 47.103 & -- & -- \\
$M_1$ & 42.67 & 44.57 & 19.76 & 62.13 & 39.96 & 93.23 & 13.23 & 22.27 & 82.43 & 40.00 & 46.025 & -- & -- \\
PureLoRA ($P_1$) & 43.70 & 45.40 & 21.48 & 66.57 & 40.44 & 93.50 & 13.37 & 24.37 & 82.54 & 59.40 & 49.077 & 95.35 & 99.02 \\
$P_1$ + WPM+RSC & 43.40 & 45.15 & 22.12 & 66.73 & 40.86 & 93.47 & 13.33 & 24.27 & 82.38 & 58.90 & 49.061 & 98.87 & 99.81 \\
$P_3$ & 44.23 & 46.81 & 24.56 & 82.40 & 39.32 & 93.73 & 13.37 & 38.57 & 83.63 & 70.70 & 53.732 & 95.35 & 99.02 \\
PureLoRA+ & 43.20 & 46.91 & 25.00 & 83.90 & 39.92 & 93.77 & 13.33 & 40.63 & 83.85 & 71.03 & 54.154 & 98.87 & 99.81 \\
\bottomrule
\end{tabular*}
\end{table*}

WPM and RSC increase the source-expert weight $\mathcal G$ and strict matching rate $\mathcal R$ by 5.10 and 0.15 percentage points on UCIT and by 3.51 and 0.79 percentage points on TriGap, respectively, while producing only small changes in the final macro score $\mathcal M$. This is because PureLoRA routing is already near saturation on both benchmarks: most inputs correctly identify the source expert and assign it a high weight, so further improvements in matching and weight allocation have a limited effect on expert composition and thus yield little improvement in generation performance. In contrast, continual learning for real-world tasks must accommodate long, growing task sequences. As similar tasks accumulate, routing must distinguish increasingly similar inputs within a larger expert pool, leaving more room for improvement. FLEX more closely reflects this practical setting through 34 tasks with shared answer formats that weaken task-identity cues~\cite{yi2026flex}. The larger performance gains from WPM and RSC on FLEX show that improving matching and weight allocation translates more effectively into generation gains when the expert pool is larger and tasks are harder to distinguish.

\begin{table*}[t]
\centering
\small
\setlength{\tabcolsep}{5pt}
\renewcommand{\arraystretch}{1.08}
\begin{tabular*}{\textwidth}{@{\extracolsep{\fill}}llrrrr@{}}
\toprule
Benchmark & Method & Seed 42 & Seed 43 & Seed 44 & Mean $\pm s$ \\
\midrule
UCIT & PureLoRA ($P_1$) & 75.118 & 74.567 & 75.958 & $75.214 \pm 0.701$ \\
UCIT & $P_1$ + WPM+RSC & 75.423 & 74.938 & 76.223 & $75.528 \pm 0.649$ \\
\midrule
TriGap & PureLoRA ($P_1$) & 49.077 & 49.135 & 49.404 & $49.205 \pm 0.174$ \\
TriGap & $P_1$ + WPM+RSC & 49.061 & 49.049 & 49.356 & $49.155 \pm 0.174$ \\
\bottomrule
\end{tabular*}
\caption{Training-seed results on UCIT and TriGap with rank-8 one-epoch experts. Seeds vary expert initialization and training order; data splits, routing features, WPM/RSC states, and decoding settings remain fixed. Both methods use the same expert pool within each seed. We report $\mathcal M$ and its sample standard deviation $s$.}
\label{tab:supp-ut-training-seeds}
\end{table*}

\subsection{Task-Level Results on FLEX}
\begin{table*}[t]
\centering
\footnotesize
\setlength{\tabcolsep}{2.5pt}
\renewcommand{\arraystretch}{1.12}
\begin{tabular*}{\textwidth}{@{\extracolsep{\fill}}l*{11}{r}@{}}
\toprule
Task & \shortstack{Multitask\\S} & \shortstack{Multitask\\M} & \shortstack{Multitask\\$P_{\mathrm{JR}}$} & MoELoRA & ProgLoRA & HiDe & SAME & DISCO & PureLoRA & \shortstack{PureLoRA+\\(W+R)} & PureLoRA+ \\
\midrule
\multicolumn{12}{l}{\textit{Image Classification}} \\
ImageNet200\_1 & 73.20 & 73.87 & \underline{74.40} & 4.17 & 72.67 & \textbf{81.40} & 51.73 & 28.37 & 54.03 & 67.63 & 72.90 \\
ImageNet200\_2 & 71.77 & 72.40 & \underline{72.73} & 14.27 & 31.97 & 65.23 & 51.13 & 42.23 & 58.53 & 70.50 & \textbf{74.83} \\
ImageNet200\_3 & \underline{76.10} & \textbf{76.77} & 52.13 & 22.73 & 24.10 & 47.70 & 51.03 & 52.07 & 58.47 & 64.17 & 65.33 \\
ImageNet200\_4 & \underline{73.13} & \textbf{74.10} & 55.00 & 23.77 & 23.90 & 55.00 & 44.97 & 51.87 & 58.87 & 67.53 & 68.47 \\
ImageNet200\_5 & \underline{76.73} & \textbf{76.83} & 55.67 & 29.03 & 29.00 & 48.10 & 41.10 & 49.70 & 55.30 & 63.73 & 64.33 \\
\midrule
\multicolumn{12}{l}{\textit{Captioning}} \\
Vizcap & 48.72 & 48.05 & \textbf{60.54} & 25.70 & 33.80 & 38.85 & 46.52 & 46.44 & 56.50 & 59.35 & \underline{60.31} \\
Flickr30k & 48.60 & 52.18 & \underline{57.42} & 36.20 & 49.19 & 52.77 & 56.88 & 56.70 & \textbf{57.53} & 56.10 & 56.47 \\
\midrule
\multicolumn{12}{l}{\textit{Multiple Choice}} \\
ArxivQA & 88.73 & 91.97 & \textbf{94.23} & 42.87 & 63.87 & 78.83 & 92.07 & 94.03 & \underline{94.10} & 93.00 & 92.53 \\
IconQA & 60.43 & 61.80 & 66.97 & 35.83 & 44.93 & 37.17 & 45.97 & 54.57 & 64.67 & \underline{69.10} & \textbf{84.23} \\
ScienceQA & 81.87 & 81.27 & 85.33 & 81.90 & 78.30 & 73.30 & 77.87 & 82.73 & 81.13 & \underline{86.00} & \textbf{89.53} \\
PMCVQA & 37.97 & 38.57 & 41.37 & 37.33 & 38.93 & 35.40 & 41.33 & 41.07 & 40.90 & \underline{41.80} & \textbf{42.40} \\
AI2D & 69.02 & 70.69 & 74.01 & 74.84 & 70.27 & 67.98 & 71.73 & 73.39 & \underline{75.47} & 74.22 & \textbf{76.51} \\
TQA & 54.69 & 55.16 & 62.65 & 62.80 & 60.08 & 53.10 & 57.72 & 60.49 & 61.78 & \underline{62.90} & \textbf{64.65} \\
StockQA & 84.40 & 84.40 & 88.83 & 88.83 & 87.30 & 63.63 & 87.83 & 85.80 & \underline{88.87} & 88.33 & \textbf{89.67} \\
\midrule
\multicolumn{12}{l}{\textit{Short-Answer VQA}} \\
CLEVR & 46.93 & 50.77 & 61.53 & 18.03 & 33.20 & 22.50 & 56.83 & 54.67 & \underline{61.57} & 58.97 & \textbf{71.43} \\
TextVQA & 46.87 & 49.10 & \textbf{54.60} & 50.83 & 46.37 & 49.63 & 53.40 & \underline{54.23} & 54.13 & 54.00 & 54.07 \\
GQA & 52.47 & 56.40 & \underline{59.93} & 58.13 & 58.47 & 56.93 & \textbf{60.10} & 58.73 & 59.00 & 58.80 & 59.70 \\
VQAv2 & 55.27 & 59.97 & \textbf{65.70} & 63.00 & 61.67 & 63.03 & 65.17 & 65.00 & 65.30 & 64.87 & \underline{65.53} \\
OCRVQA & 58.40 & 61.17 & 63.73 & 61.13 & 60.80 & 61.23 & 63.60 & \textbf{64.63} & \underline{64.27} & 62.70 & 60.10 \\
DocVQA & 28.13 & 29.14 & 30.35 & 28.44 & 27.95 & 23.25 & 28.06 & 29.97 & 30.18 & \underline{31.13} & \textbf{32.26} \\
ChartQA & 14.56 & 16.24 & \underline{18.60} & 13.36 & 12.00 & 10.04 & 15.04 & 14.56 & 16.76 & 17.84 & \textbf{20.04} \\
InfographicVQA & 35.69 & 35.86 & 39.67 & 36.16 & 36.14 & 36.20 & 38.89 & 39.07 & 39.40 & \textbf{40.09} & \underline{39.94} \\
Roadside & 9.57 & 8.70 & \underline{11.17} & 7.83 & 7.80 & 7.63 & 10.80 & 8.80 & 10.37 & 11.00 & \textbf{13.40} \\
ChemVQA & 38.27 & 37.13 & 38.73 & 28.43 & 30.27 & 13.73 & 32.27 & 37.70 & 38.30 & \underline{41.80} & \textbf{64.43} \\
FloodNetVQA & 80.14 & 81.29 & \underline{81.56} & 75.56 & 70.65 & 46.54 & 73.27 & 74.41 & 81.07 & 80.63 & \textbf{83.31} \\
AOKVQA & 46.52 & 50.26 & \underline{59.42} & 51.09 & 46.79 & 54.11 & 54.71 & 55.36 & 56.91 & 59.12 & \textbf{59.66} \\
OKVQA & 51.57 & 55.17 & \textbf{65.11} & 61.18 & 57.71 & 61.91 & 62.70 & 63.36 & 64.26 & 63.63 & \underline{64.29} \\
ArtVQA & 23.43 & 23.87 & \underline{25.83} & 21.43 & 20.00 & 9.23 & 18.13 & 18.67 & 24.43 & 25.73 & \textbf{26.80} \\
MathVista & \textbf{32.60} & \textbf{32.60} & 28.80 & 28.80 & 31.00 & 26.20 & 28.00 & 25.80 & 26.40 & 30.80 & \underline{31.80} \\
PathVQA & 53.10 & 53.30 & \underline{56.10} & 47.13 & 44.63 & 27.67 & 38.30 & 38.27 & 51.93 & 54.17 & \textbf{58.00} \\
PlantVillageVQA & 54.93 & 54.33 & 57.80 & 50.63 & 47.20 & 26.30 & 50.80 & 50.83 & 56.80 & \underline{58.03} & \textbf{61.63} \\
SLAKE & 66.16 & 66.83 & 70.34 & 58.37 & 55.04 & 39.45 & 58.65 & 56.27 & 63.88 & \underline{72.34} & \textbf{79.56} \\
VQARAD & 39.91 & 44.79 & 47.23 & \underline{49.00} & 46.78 & 37.47 & 40.13 & 42.57 & 45.68 & 47.89 & \textbf{49.45} \\
ACL-OCR & 37.31 & 38.39 & \textbf{39.91} & 39.26 & 39.05 & 37.74 & 38.83 & 38.39 & \underline{39.48} & \underline{39.48} & 37.31 \\
\midrule
Overall $\mathcal M$ & 53.45 & 54.81 & 56.39 & 42.00 & 45.35 & 44.39 & 50.16 & 50.32 & 54.60 & \underline{56.98} & \textbf{59.85} \\
\bottomrule
\end{tabular*}
\caption{Seed-42 per-task FLEX scores for the methods in Table~\ref{tab:flex-main}~\cite{NEURIPS2024_6a45500d,yu-etal-2025-progressive,guo-etal-2025-hide,pmlr-v306-xie26v,Guo_2025_ICCV,yi2026flex}. $\mathcal M$ averages all 34 tasks. HiDe denotes HiDe-LLaVA. PureLoRA and PureLoRA+ (W+R) use one-epoch experts; PureLoRA+ adds ECS. W+R denotes WPM+RSC. Bold and underlined values mark the best and second-best scores in each row, respectively.}
\label{tab:sup-flex-task-results}
\end{table*}

Table~\ref{tab:sup-flex-task-results} reports all 34 task scores underlying the main FLEX comparison. PureLoRA+ improves 29 of the 34 tasks relative to PureLoRA. The largest gains include ChemVQA (+26.13), IconQA (+19.56), SLAKE (+15.68), and CLEVR (+9.86). Scores decrease on OCRVQA and Flickr30k.

\FloatBarrier

\subsection{Training-Seed Variability on FLEX}
\label{supp:flex-seeds}
We repeat LoRA training with seeds 42, 43, and 44, varying expert initialization and within-task training order while fixing the data split, feature buffer, WPM/RSC states, and deterministic decoding. Each run evaluates all 34 tasks and 85,037 test examples. Table~\ref{tab:sup-flex-seeds} reports individual scores and their mean with sample standard deviation $s$ (denominator $n-1$). The routing metrics $\mathcal G$ and $\mathcal R$ are unchanged across training seeds because the frozen features and routing states are fixed.

\begin{table}[H]
\centering
\footnotesize
\setlength{\tabcolsep}{2pt}
\renewcommand{\arraystretch}{1.1}
\begin{tabular*}{\linewidth}{@{\extracolsep{\fill}}lrrrr@{}}
\toprule
Method & Seed 42 & Seed 43 & Seed 44 & Mean $\pm s$\\
\midrule
PureLoRA+ (W+R) & 56.982 & 57.240 & 57.121 & $57.114\pm0.129$\\
PureLoRA+ & 59.849 & 59.739 & 59.824 & $59.804\pm0.058$\\
\bottomrule
\end{tabular*}
\caption{FLEX training-seed results. W+R denotes WPM+RSC. Each score averages the official scores of all 34 tasks.}
\label{tab:sup-flex-seeds}
\end{table}

\FloatBarrier

\section{Joint-Training Analysis}
\label{supp:interference}

\subsection{Local Effects of Cross-Task Updates}

Let $\vartheta$ collect all jointly trainable parameters. For M, $\vartheta=(\Theta,\psi)$ contains all expert factors and router parameters, excluding the frozen backbone $\Theta_0$. Let $\mathcal L_i(\vartheta)$ be task $i$'s average answer loss on fixed diagnostic inputs, and $\delta_j$ the complete parameter increment produced by an optimizer step on task $j$. This increment incorporates the optimizer state. Write $g_i=\nabla_\vartheta\mathcal L_i(\vartheta)$ and $H_i=\nabla_\vartheta^2\mathcal L_i$. Taylor expansion along the update segment gives
\begin{equation}
\begin{aligned}
&\mathcal L_i(\vartheta+\delta_j)-\mathcal L_i(\vartheta)\\
&\quad=g_i^\top\delta_j+
\tfrac12\delta_j^\top H_i(\vartheta+\xi\delta_j)\delta_j,
\end{aligned}
\label{eq:sup-taylor}
\end{equation}
where $\xi\in(0,1)$. A negative first-order term points toward lower target loss, and a positive term toward higher loss~\cite{NEURIPS2020_3fe78a8a,NEURIPS2021_9d27fdf2}. If $\|H_i\|_2\leq\beta_i$ along the segment, the second-order term is at least $-\beta_i\|\delta_j\|_2^2/2$. Hence
\begin{equation}
\begin{aligned}
g_i^\top\delta_j&>\frac{\beta_i}{2}\|\delta_j\|_2^2\\
&\Longrightarrow\ 
\mathcal L_i(\vartheta+\delta_j)>\mathcal L_i(\vartheta).
\end{aligned}
\label{eq:sup-sufficient}
\end{equation}
This is a sufficient condition for an other-task update to strictly increase the target loss.

Independent training changes only the current task's parameter block. Task $i$'s fixed single-expert path depends only on $\Theta_i$, so for $j\neq i$,
\begin{equation}
\mathcal L_i^{\mathrm{single}}(\Theta_i;\Theta_j+\delta_j)
=\mathcal L_i^{\mathrm{single}}(\Theta_i;\Theta_j).
\label{eq:sup-isolation}
\end{equation}
Tasks maintain separate adaptation parameters during training; inference routing in Eq.~\eqref{eq:sup-expert-path} determines their combined contributions.

\subsection{CLEVR and Vizcap Update Interventions}
\label{supp:interventions}

The CLEVR diagnostic starts from UCIT M3 with rank 16 per expert. All branches copy the same model, Adam state, and random state and use a fixed schedule of 256 task batches with learning rate $2\times10^{-5}$. Each step contains 16 QAs; 50 steps use CLEVR and 206 use the other five tasks, interleaved in a predetermined order.

The interleaved branch performs all steps, the target-only branch keeps the 50 CLEVR steps, and the other-task-only branch keeps the remaining 206. Skipped steps do not update the optimizer. Interleaved and target-only branches use the same 800 CLEVR training QAs in the same order. The reduced-learning-rate branch retains all steps and uses $10^{-5}$ only on other-task steps. Each branch is evaluated on all 3,000 CLEVR test inputs.

\begin{table}[t]
\centering
\small
\caption{CLEVR update interventions from M3. QA counts measure CLEVR exposure; steps count optimizer updates.}
\label{tab:sup-clevr}
\setlength{\tabcolsep}{4pt}
\begin{tabular}{@{}p{0.43\linewidth}rrr@{}}
\toprule
Branch & \shortstack{CLEVR\\QAs} & Steps & Score\\
\midrule
Initial M3 & 0 & 0 & 80.43\\
Interleaved & 800 & 256 & 82.17\\
Target only & 800 & 50 & \textbf{83.40}\\
Other tasks only & 0 & 206 & 79.60\\
Other-task LR $\times0.5$ & 800 & 256 & 82.80\\
\bottomrule
\end{tabular}
\end{table}

Keeping the same 800 target QAs while removing other-task updates raises the score from 82.17 to 83.40. Other-task-only updates reduce it to 79.60, and halving their learning rate yields 82.80 (Table~\ref{tab:sup-clevr}).

For Vizcap, we start from M1 of the same UCIT rank-16 trajectory. Branches share the initial model, Adam state, and random state and use the same schedule of 256 task batches and QA indices as the CLEVR study, with a fixed learning rate of $2\times10^{-5}$. There are 43 Vizcap steps (688 QAs) and 213 other-task steps. The reduced-learning-rate branch changes only the latter steps to $10^{-5}$. Skipped steps perform no optimizer update. The initial model and all branches are evaluated on the 3,000 Vizcap test inputs using the official captioning metric.

\begin{table}[t]
\centering
\small
\caption{Vizcap interventions from M1. QA counts measure target exposure; steps count actual optimizer updates.}
\label{tab:sup-vizcap}
\setlength{\tabcolsep}{4pt}
\begin{tabular}{@{}p{0.43\linewidth}rrr@{}}
\toprule
Branch & \shortstack{Vizcap\\QAs} & Steps & Score\\
\midrule
Initial M1 & 0 & 0 & 59.07\\
Interleaved & 688 & 256 & 59.78\\
Target only & 688 & 43 & \textbf{59.89}\\
Other tasks only & 0 & 213 & 59.52\\
Other-task LR $\times0.5$ & 688 & 256 & 59.83\\
\bottomrule
\end{tabular}
\end{table}

With identical target-task exposure, Vizcap-only updates improve over interleaving by 0.11 points; reducing the other-task learning rate improves by 0.05 points (Table~\ref{tab:sup-vizcap}). Both interleaved and target-only updates improve over M1.

\subsection{FLEX Single-Step Interventions}

The FLEX diagnostic starts from rank-8 M2. Each of 34 source tasks provides two 16-QA batches, yielding 68 one-step interventions. Every intervention copies the same model, Adam state, and random state, measures answer NLL on 200 fixed QAs spanning six target tasks, and restores the entire initial training state afterward.

Let $\delta_j$ denote the actual source-batch update and $\delta_0$ the update retaining the original Adam momentum with zero current gradient. The current batch's additional effect is
\begin{equation}
\Delta_{i\leftarrow j}^{\mathrm{batch}}
=\mathcal L_i(\vartheta+\delta_j)-\mathcal L_i(\vartheta+\delta_0).
\label{eq:sup-adam-control}
\end{equation}
Both updates retain Adam's history, and the difference between their readouts isolates the current source batch's additional effect. Counting other-task batch--target-task pairs gives $34\times2\times6-12=396$, excluding 12 pairs whose source and readout task coincide.

\begin{table}[t]
\centering
\small
\caption{FLEX M2 source-update effects relative to the zero-current-gradient Adam control. The target tasks are ImageNet200\_1, ArxivQA, Vizcap, IconQA, CLEVR, and ChemVQA. NLL increases when $\Delta>10^{-5}$, decreases when $\Delta<-10^{-5}$, and is otherwise within threshold.}
\label{tab:sup-flex-update}
\setlength{\tabcolsep}{4pt}
\begin{tabular}{@{}lrrrr@{}}
\toprule
State & Pairs & Higher & Lower & Within\\
\midrule
M2, $34\times r8$ & 396 & 123 & 140 & 133\\
\bottomrule
\end{tabular}
\end{table}

Other-task batches raise the target NLL in 123 pairs and lower it in 140, so other-task updates produce both interference and positive transfer across source--target pairs (Table~\ref{tab:sup-flex-update}).

\subsection{The Cost of a Common Checkpoint}
\label{supp:timing}

Figure~\ref{fig:task-epoch-curves} subtracts each task's highest measured score from its training trajectory; negative values show the deficit in score points. Stars mark the earliest epoch in ties; visually offset markers are linked to their true positions.

For the measured candidate epochs $\mathcal E$ and official test score $S_i(e)$, the gap between task-wise test maxima and the best shared checkpoint is
\begin{equation}
\begin{aligned}
\Delta_{\mathrm{time}}={}&\frac1T\sum_{i=1}^{T}\max_{e\in\mathcal E}S_i(e)\\
&-\max_{e\in\mathcal E}\frac1T\sum_{i=1}^{T}S_i(e)\geq0.
\end{aligned}
\label{eq:sup-timing-gap}
\end{equation}
Nonnegativity follows because each task's maximum is at least its score at any common epoch. Task-wise test maxima exceed the best shared checkpoint by 1.033 points on UCIT and 0.580 on TriGap (Table~\ref{tab:sup-timing}).

\begin{table}[!htbp]
\centering
\small
\setlength{\tabcolsep}{3pt}
\begin{tabular*}{\linewidth}{@{\extracolsep{\fill}}lrrr@{}}
\toprule
Benchmark & \shortstack{Best\\shared} & \shortstack{Task-wise\\maxima} & Gap\\
\midrule
UCIT & 79.242 & 80.275 & 1.033\\
TriGap & 53.361 & 53.941 & 0.580\\
\bottomrule
\end{tabular*}
\caption{Shared and task-wise maxima of M's test trajectories, using rank 16 per expert and candidate epochs $\{1,2,3,3.5\}$.}
\label{tab:sup-timing}
\end{table}

Task-specific peak epochs differ across the four candidates. UCIT has two task peaks at each of epochs 2, 3, and 3.5. TriGap has one at epoch 1, two at epoch 2, five at epoch 3, and two at epoch 3.5; FloodNetVQA ties at epochs 3 and 3.5 and is counted at the earlier epoch. P stores parameters by task, allowing experts from different training stages to coexist.

\subsection{Theoretical Comparison of Joint, Continual, and Independent Adaptation}
\label{sec:theory_comparison}

\paragraph{Setup and Risk Decomposition}
Let $\mathcal{P}_i$ denote the test distribution of task $i \in \{1,\dots,T\}$ ($T \ge 2$) and $\ell(x,y;f) \ge 0$ a per-example loss (e.g., Eq.~\eqref{eq:sup-answer} or $1 - \mathrm{Score}$ for a $[0,1]$-bounded metric). Let $\bar{\mathcal{P}}$ be the task-balanced mixture sampling $i \sim \mathrm{Unif}\{1,\dots,T\}$ and $(x,y) \sim \mathcal{P}_i$. Define the task-$i$ risk and multi-task risk as
\begin{equation}
\label{eq:risk_def}
\mathcal{R}_i(f) := \mathbb{E}_{(x,y)\sim\mathcal{P}_i}\big[\ell(x,y;f)\big], \quad
\mathcal{R}(f) := \frac{1}{T}\sum_{i=1}^{T}\mathcal{R}_i(f).
\end{equation}
All identities below hold identically for any fixed task weights. Under the matched LoRA $A/B$ parameter budget of Supplement~B.4, let $\mathcal{F}_S$ denote single rank-$(T\times r)$ LoRA models (shared by $S$ and $\mathrm{SeqFT}$), $\mathcal{F}_M$ denote $T$ rank-$r$ experts with module- and token-wise linear routers (shared by $M$ and $\mathrm{MoELoRA}$), and $\mathcal{F}_P$ denote $T$ rank-$r$ experts composed via a fixed input-level external router $q^P(x) \in \Delta^{T-1}$ from frozen global features $\phi(x)$ (Eq.~\eqref{eq:sup-expert-path}).

For independently trained experts $\{\Theta_i^*\}_{i=1}^{T}$ (which incur zero forgetting by Eq.~\eqref{eq:sup-isolation}), define the oracle-routed isolated risk $\mathcal{R}^*_{\mathrm{iso}} := \frac{1}{T}\sum_{i=1}^{T}\mathcal{R}_i(\Theta_i^*)$. For any joint model $J \in \{S,M\}$ evaluated at checkpoint $e \in \mathcal{E}$ and any PureLoRA model $P$, letting $\Delta_{\mathrm{joint}}(J) := \mathcal{R}(J) - \mathcal{R}^*_{\mathrm{iso}}$ and $\Delta_{\mathrm{route}}(P) := \mathcal{R}(P) - \mathcal{R}^*_{\mathrm{iso}}$ yields
\begin{equation}
\label{eq:risk_diff}
\mathcal{R}(P) - \mathcal{R}(J) = \Delta_{\mathrm{route}}(P) - \Delta_{\mathrm{joint}}(J),
\end{equation}
where $\Delta_{\mathrm{joint}}(J)$ further decomposes into the shared-checkpoint cost (Eq.~\eqref{eq:sup-timing-gap}) and net cross-task interference versus transfer (Secs.~D.1 and~D.3):
\begin{equation}
\label{eq:joint_decomp}
\begin{aligned}
\Delta_{\mathrm{joint}}(J)
&= \underbrace{\mathcal{R}(J^{(e)}) - \frac{1}{T}\sum_{i=1}^{T}\min_{e'\in\mathcal{E}}\mathcal{R}_i(J^{(e')})}_{\Delta_{\mathrm{time}}(J)\,\ge\,0} \\
&\quad + \underbrace{\frac{1}{T}\sum_{i=1}^{T}\Big[\min_{e'\in\mathcal{E}}\mathcal{R}_i(J^{(e')}) - \mathcal{R}_i(\Theta_i^*)\Big]}_{\Delta_{\mathrm{int}}(J)}.
\end{aligned}
\end{equation}

\paragraph{Within-Paradigm Upper Bounds}
\begin{proposition}[$S$ vs.\ $\mathrm{SeqFT}$ and $M$ vs.\ $\mathrm{MoELoRA}$]
\label{prop:upper_bounds}
Let $\mathcal{R}^*_S := \inf_{f\in\mathcal{F}_S}\mathcal{R}(f)$ and $\mathcal{R}^*_M := \inf_{f\in\mathcal{F}_M}\mathcal{R}(f)$, and let $f^{\mathrm{SeqFT}} \in \mathcal{F}_S$ and $f^{\mathrm{MoELoRA}} \in \mathcal{F}_M$ be the final models after task $T$. Then
\begin{equation}
\label{eq:hypothesis_bounds}
\mathcal{R}^*_M \le \mathcal{R}^*_S \le \mathcal{R}(f^{\mathrm{SeqFT}}), \quad
\mathcal{R}^*_M \le \mathcal{R}(f^{\mathrm{MoELoRA}}).
\end{equation}
Moreover, for either continual trajectory $\{f^{(t)}\}_{t=1}^{T} \subset \mathcal{F} \in \{\mathcal{F}_S,\mathcal{F}_M\}$ with joint optimum $\mathcal{R}^*_{\mathrm{joint}}$, the excess risk decomposes as
\begin{equation}
\label{eq:cf_decomp}
\begin{aligned}
\mathcal{R}(f^{(T)}) - \mathcal{R}^*_{\mathrm{joint}}
&= \underbrace{\frac{1}{T}\sum_{i=1}^{T-1}\big[\mathcal{R}_i(f^{(T)}) - \mathcal{R}_i(f^{(i)})\big]}_{\text{Cumulative Forgetting }\mathcal{F}_{\mathrm{CF}}} \\
&\quad + \underbrace{\frac{1}{T}\sum_{i=1}^{T}\mathcal{R}_i(f^{(i)}) - \mathcal{R}^*_{\mathrm{joint}}}_{\text{Sequential-Plasticity Gap}} \ge 0.
\end{aligned}
\end{equation}
\end{proposition}

\begin{proof}
Feasibility ($f^{\mathrm{SeqFT}} \in \mathcal{F}_S$, $f^{\mathrm{MoELoRA}} \in \mathcal{F}_M$) and the representational inclusion $\mathcal{F}_S \subseteq \mathcal{F}_M$ (Supplement~B.4, Eqs.~\eqref{eq:sup-rank-blocks}--\eqref{eq:sup-containment}) directly give \eqref{eq:hypothesis_bounds}. Adding and subtracting $\frac{1}{T}\sum_{i=1}^{T-1}\mathcal{R}_i(f^{(i)})$ yields \eqref{eq:cf_decomp}.
\end{proof}

Up to finite-epoch non-convex optimization error, $S$ and $M$ therefore serve as hypothesis-space upper bounds for $\mathrm{SeqFT}$ and $\mathrm{MoELoRA}$, respectively; by \eqref{eq:cf_decomp}, their empirical deficit reflects both the sequential-plasticity gap and---primarily in practice---cumulative forgetting $\mathcal{F}_{\mathrm{CF}}$ (e.g., MoELoRA $42.00$ vs.\ $M$ $54.81$ on FLEX, Table~\ref{tab:flex-main}).

\paragraph{Non-Dominance Between Joint Training and PureLoRA}
\begin{proposition}[Incomparability of $S/M$ and $P$]
\label{prop:non_dominance}
In general, $\mathcal{F}_M \not\subseteq \mathcal{F}_P$ and $\mathcal{F}_P \not\subseteq \mathcal{F}_M$; moreover, there exist task suites where $\mathcal{R}(P) < \mathcal{R}^*_M \le \mathcal{R}^*_S$ as well as suites where $\mathcal{R}^*_M \le \mathcal{R}^*_S < \mathcal{R}(P)$.
\end{proposition}

\begin{proof}
Consider a single adapted linear layer ($W_0=0, \kappa=1, r=1$, $d \ge 2$) with $T=2$ and squared loss $\ell(x,y;f) = \|h' - y\|_2^2$.
\begin{itemize}
\item \emph{$\mathcal{F}_P \not\subseteq \mathcal{F}_M$ and $\mathcal{R}(P) < \mathcal{R}^*_M \le \mathcal{R}^*_S$:} Let both tasks share the same unit token input $h \in \mathbb{R}^d$ ($\|h\|_2=1$) while having distinct global features $\phi_1 \neq \phi_2$ and opposite targets $y = +h$ (task~1) and $y = -h$ (task~2). Any $f \in \mathcal{F}_M$ depends only on $h$ and produces a single vector $v = \Delta W^M(h)h$ on both tasks, whereas $P$ sets $\Delta W_{1,2}^* = \pm hh^\top$ with exact global routing $q^P(\phi_1)=(1,0)$ and $q^P(\phi_2)=(0,1)$, giving
\begin{equation*}
\begin{aligned}
\mathcal{R}(f)
&= \frac{1}{2}\big(\|v-h\|_2^2 + \|v+h\|_2^2\big) \\
&= \|v\|_2^2 + 1 \ge 1 > 0 = \mathcal{R}(P).
\end{aligned}
\end{equation*}
Hence $\mathcal{R}(P) = 0 < 1 \le \mathcal{R}^*_M \le \mathcal{R}^*_S$, and this exact mapping lies in $\mathcal{F}_P \setminus \mathcal{F}_M$.
\item \emph{$\mathcal{F}_M \not\subseteq \mathcal{F}_P$ and $\mathcal{R}^*_M \le \mathcal{R}^*_S < \mathcal{R}(P)$:} Fix a constant global feature $\phi(x) \equiv \phi_0$. Every $f \in \mathcal{F}_P$ uses a constant weight vector $q_0 = q^P(\phi_0) \in \Delta^1$ and is therefore strictly linear in $h$ ($h \mapsto \Delta W(q_0)h$). By contrast, $\mathcal{F}_M$ contains nonlinear token-routed maps such as $h \mapsto \mathrm{softmax}(e_1^\top h, 0)_1 (e_1 e_1^\top)h$ (where $f(-e_1) \neq -f(e_1)$), proving $\mathcal{F}_M \not\subseteq \mathcal{F}_P$. Now let task~1 have $(h,y)=(e_1,e_1)$ and task~2 have $(h,y)=(e_2,e_2)$ for orthonormal $e_1 \perp e_2$. Any rank-1 minimizer $\Delta W_i^*$ of task~$i$ satisfies $\Delta W_i^* e_i = e_i$, so $\Delta W_i^* = e_i v_i^\top$ with $v_i^\top e_i = 1$ ($i=1,2$). Under any constant router $q_0=(q_1,q_2)\in\Delta^1$, orthogonality gives
\begin{equation*}
\begin{aligned}
&\|\Delta W(q_0)e_1 - e_1\|_2^2 \\
&\quad= (q_1 - 1)^2 + q_2^2(v_2^\top e_1)^2 \ge (q_1 - 1)^2, \\
&\|\Delta W(q_0)e_2 - e_2\|_2^2 \\
&\quad= (q_2 - 1)^2 + q_1^2(v_1^\top e_2)^2 \ge (q_2 - 1)^2,
\end{aligned}
\end{equation*}
whence $\mathcal{R}(P) \ge \frac{1}{2}[(q_1-1)^2 + (q_2-1)^2] \ge \frac{1}{4}$. Meanwhile, $S$ (rank $2r=2$) takes $\Delta W^S = e_1 e_1^\top + e_2 e_2^\top$, yielding $\mathcal{R}^*_M = \mathcal{R}^*_S = 0 < \frac{1}{4} \le \mathcal{R}(P)$.
\end{itemize}
\end{proof}

\paragraph{Routing Thresholds for Hard and Soft Composition}
Let $R_i := \mathbb{P}_{x\sim\mathcal{P}_i}(\hat{i}(x)=i)$ and $\bar{R} := \frac{1}{T}\sum_{i=1}^{T}R_i$ denote task-averaged strict matching accuracy; the sample-weighted percentage $R$ in Sec.~6.1 equals $100\bar{R}$ on task-balanced benchmarks (UCIT) and is its sample-weighted counterpart on TriGap and FLEX. For hard routing ($q_j = \mathbf{1}[j=\hat{i}(x)]$), define the conditional misrouting penalty and its upper bound $B_{\max} := \max_i \max(0, \delta_i^{\mathrm{mis}})$, where
\begin{equation*}
\delta_i^{\mathrm{mis}} := \mathbb{E}_{\mathcal{P}_i}\big[\ell(x,y;\Theta_{\hat{i}(x)}^*) - \ell(x,y;\Theta_i^*) \mid \hat{i}(x)\neq i\big].
\end{equation*}
For soft routing ($\Delta W(q)=\sum_{j=1}^T q_j \Delta W_j$ with $q(x;\alpha)=\mathrm{softmax}(\alpha s(x))$), let $G := \frac{1}{T}\sum_{i=1}^{T}\mathbb{E}_{\mathcal{P}_i}[q_i(x)] \in [0,1]$ (reported in percent as $100G$ in Sec.~6.1), and for $\gamma > 0$ define the $\gamma$-margin routing accuracy
\begin{equation*}
\bar{R}(\gamma) := \frac{1}{T}\sum_{i=1}^{T}\mathbb{P}_{\mathcal{P}_i}\!\Big(s_i(x) - \max_{j\neq i} s_j(x) \ge \gamma\Big).
\end{equation*}

\begin{theorem}[Routing Thresholds for $\mathcal{R}(P) < \mathcal{R}(J)$]
\label{thm:routing_thresholds}
Assume $\Delta_{\mathrm{joint}}(J) > 0$.
\begin{enumerate}
\item \textbf{Hard routing:} The routing excess risk satisfies
\begin{equation}
\label{eq:hard_bound}
\Delta_{\mathrm{route}}(P_{\mathrm{hard}})
= \frac{1}{T}\sum_{i=1}^{T}(1 - R_i)\,\delta_i^{\mathrm{mis}}
\le (1 - \bar{R})\,B_{\max}.
\end{equation}
Hence, when $B_{\max} > 0$, $\mathcal{R}(P_{\mathrm{hard}}) < \mathcal{R}(J)$ holds whenever
\begin{equation}
\label{eq:hard_thresh}
\bar{R} > 1 - \frac{\Delta_{\mathrm{joint}}(J)}{B_{\max}}.
\end{equation}
Conversely, if $\delta_i^{\mathrm{mis}} \ge b_{\min} > 0$ for all $i$, then $\bar{R} > 1 - \Delta_{\mathrm{joint}}(J)/b_{\min}$ is necessary.
\item \textbf{Soft routing:} Suppose $\Delta W \mapsto \ell(x,y;\Delta W)$ is $L_i$-Lipschitz on $\mathrm{conv}\{\Delta W_j\}$, and let $C_{\max} := \max_i \big(L_i \max_{j\neq i}\|\Delta W_j - \Delta W_i\|\big) > 0$ and $\tau := \Delta_{\mathrm{joint}}(J)/C_{\max}$. Then
\begin{equation}
\label{eq:soft_g_bound}
\Delta_{\mathrm{route}}(P_{\mathrm{soft}}) \le C_{\max}(1 - G),
\end{equation}
so $\mathcal{R}(P_{\mathrm{soft}}) < \mathcal{R}(J)$ whenever $G > 1 - \tau$. Moreover, for any $\alpha, \gamma > 0$,
\begin{equation}
\label{eq:soft_margin_bound}
\begin{aligned}
1 - G(\alpha)
&\le \big(1 - \bar{R}(\gamma)\big) \\
&\quad + \bar{R}(\gamma)\,\frac{(T-1)e^{-\alpha\gamma}}{1 + (T-1)e^{-\alpha\gamma}},
\end{aligned}
\end{equation}
which guarantees $\mathcal{R}(P_{\mathrm{soft}}(\alpha)) < \mathcal{R}(J)$ for $\tau \in (0,1)$ whenever
\begin{equation}
\label{eq:soft_alpha_thresh}
\begin{aligned}
&\bar{R}(\gamma) > 1 - \tau, \\
&\alpha > \frac{1}{\gamma}\ln\!\left(\frac{(T-1)(1 - \tau)}{\tau - (1 - \bar{R}(\gamma))}\right).
\end{aligned}
\end{equation}
\end{enumerate}
\end{theorem}

\begin{proof}
(1)~Conditioning on $\hat{i}(x)\neq i$ yields $\mathcal{R}_i(P_{\mathrm{hard}}) - \mathcal{R}_i(\Theta_i^*) = (1 - R_i)\delta_i^{\mathrm{mis}}$; averaging over $i$ gives \eqref{eq:hard_bound}, and substituting into \eqref{eq:risk_diff} gives \eqref{eq:hard_thresh} and the necessity bound.

(2)~Since $\Delta W(q(x)) - \Delta W_i = \sum_{j\neq i}q_j(x)(\Delta W_j - \Delta W_i)$, Lipschitz continuity and the triangle inequality yield
\begin{equation*}
\begin{aligned}
\ell(x,y;\Delta W(q)) &- \ell(x,y;\Delta W_i) \\
&\le L_i \|\Delta W(q) - \Delta W_i\| \\
&\le L_i \Big(\max_{j\neq i}\|\Delta W_j - \Delta W_i\|\Big)(1 - q_i(x)),
\end{aligned}
\end{equation*}
whose expectation gives \eqref{eq:soft_g_bound}. On the margin event $E_{i,\gamma} := \{s_i(x) - \max_{j\neq i}s_j(x) \ge \gamma\}$, monotonicity of $u/(1+u)$ gives
\begin{equation*}
1 - q_i(x;\alpha) \le \frac{(T-1)e^{-\alpha\gamma}}{1 + (T-1)e^{-\alpha\gamma}},
\end{equation*}
while $1 - q_i(x;\alpha) \le 1$ on $E_{i,\gamma}^c$. Taking expectations and averaging over $i$ proves \eqref{eq:soft_margin_bound}; requiring the right-hand side of \eqref{eq:soft_margin_bound} to be strictly below $\tau$ solves directly to \eqref{eq:soft_alpha_thresh}.
\end{proof}

\paragraph{Why Finite-Scale Soft Routing Can Outperform Hard Routing}
\begin{proposition}[Soft vs.\ Hard Routing under Imperfect Matching]
\label{prop:soft_vs_hard}
Suppose $\ell(x,y;\Delta W)$ is locally convex on $\mathrm{conv}\{\Delta W_j\}$ (e.g., in the linearized LoRA regime) and $|\ell(x,y;\Delta W_j) - \ell(x,y;\Delta W_{\hat{i}(x)})| \le B$ for all $j$. Write $\hat{i} := \hat{i}(x)$ and define the harmful non-top-1 set $H(x,y) := \{j \neq \hat{i} : \ell(x,y;\Delta W_j) > \ell(x,y;\Delta W_{\hat{i}})\}$. Then for every input $x$,
\begin{equation}
\label{eq:jensen_soft_hard}
\begin{aligned}
&\ell(x,y;\Delta W(q(x;\alpha))) - \ell(x,y;\Delta W_{\hat{i}}) \\
&\quad\le \sum_{j\neq \hat{i}} q_j(x;\alpha)\big(\ell(x,y;\Delta W_j) - \ell(x,y;\Delta W_{\hat{i}})\big).
\end{aligned}
\end{equation}
Assume further that: (i)~all harmful alternatives maintain a uniform score margin, i.e., $s_{\hat{i}}(x) - s_j(x) \ge \gamma_+ > 0$ for $\bar{\mathcal{P}}$-a.e.\ $(x,y,i)$ and all $j \in H(x,y)$; and (ii)~there exists a subset $U$ with $p_U := \bar{\mathcal{P}}(U) > 0$ on which inputs are misrouted ($\hat{i} \neq i$) with smaller gap $s_{\hat{i}}(x) - s_i(x) \le \gamma_- < \gamma_+$ ($0 \le \gamma_-$) and strictly lower source-expert loss $\ell(x,y;\Delta W_{\hat{i}}) - \ell(x,y;\Delta W_i) \ge \delta > 0$. Then $\mathcal{R}(P_{\mathrm{soft}}(\alpha)) < \mathcal{R}(P_{\mathrm{hard}})$ holds for every finite $\alpha$ satisfying
\begin{equation}
\label{eq:soft_beats_hard_alpha}
\alpha > \frac{1}{\gamma_+ - \gamma_-}\ln\!\left(\frac{BT(T-1)}{\delta\,p_U}\right).
\end{equation}
\end{proposition}

\begin{proof}
Jensen's inequality gives $\ell(\Delta W(q)) \le \sum_{j=1}^T q_j \ell(\Delta W_j)$; subtracting $\ell(\Delta W_{\hat{i}})$ yields \eqref{eq:jensen_soft_hard}. For every harmful expert $j \in H(x,y)$, $q_j(x;\alpha) \le e^{-\alpha(s_{\hat{i}}-s_j)} \le e^{-\alpha\gamma_+}$, so the positive terms in \eqref{eq:jensen_soft_hard} sum to at most $B(T-1)e^{-\alpha\gamma_+}$. All remaining terms ($j \notin H(x,y)$) are non-positive; on $U$, the source expert satisfies $i \notin H(x,y)$, $\ell_i - \ell_{\hat{i}} \le -\delta$, and
\begin{equation*}
q_i(x;\alpha) = \frac{e^{-\alpha(s_{\hat{i}}-s_i)}}{\sum_{k=1}^{T}e^{\alpha(s_k - s_{\hat{i}})}} \ge \frac{1}{T}e^{-\alpha\gamma_-}.
\end{equation*}
Taking expectation over $\bar{\mathcal{P}}$ gives
\begin{equation*}
\begin{aligned}
&\mathcal{R}(P_{\mathrm{soft}}(\alpha)) - \mathcal{R}(P_{\mathrm{hard}}) \\
&\quad\le B(T-1)e^{-\alpha\gamma_+} - \frac{\delta\,p_U}{T}e^{-\alpha\gamma_-},
\end{aligned}
\end{equation*}
which is strictly negative for all finite $\alpha$ obeying \eqref{eq:soft_beats_hard_alpha}.
\end{proof}

\paragraph{Connection to Benchmarks and PureLoRA+}
By \eqref{eq:soft_alpha_thresh}, controlling dilution requires $\alpha$ to scale as $\gamma^{-1}\ln(T-1)$. On UCIT ($T=6$) and TriGap ($T=10$), distinct instructions yield large $\gamma$, giving $R>99\%$ and $100G>93\%$ at $\alpha=28$ so that $\Delta_{\mathrm{route}}(P) \ll \Delta_{\mathrm{joint}}(J)$ and $P$ surpasses $S$ and $M$ (Table~\ref{tab:expert-retrieval}a). On 34-task FLEX, larger $T$ and shared answer-format prompts shrink $\gamma$ and reduce $100G$ to ${\approx}60\%$, causing default $P$ to trail $M$ at three epochs; eliminating routing error on the FLEX ImageNet diagnostic subset (Table~\ref{tab:expert-retrieval}b) raises $P$ from $60.63\%$ to $85.94\%$ versus $M$'s $80.94\%$, confirming a positive task-level joint deficit ($\mathcal{R}_i(M) > \mathcal{R}_i(\Theta_i^*)$) on these subtasks. Correspondingly, ECS retains task-specific validation optima, bypassing the shared-checkpoint constraint $\Delta_{\mathrm{time}}(J)$ and lowering $\mathcal{R}^*_{\mathrm{iso}}$ (thereby enlarging $\Delta_{\mathrm{joint}}(J)$); WPM enlarges $\gamma$ and $\bar{R}(\gamma)$; and RSC learns a finite $\alpha^*$ that raises $G(\alpha)$ without triggering the $\alpha \to \infty$ hard-routing error amplification characterized by Proposition~\ref{prop:soft_vs_hard} (matching Fig.~\ref{fig:routing-scale}: soft $56.272$ vs.\ hard $54.261$).

\FloatBarrier

\section{Qualitative Results}
\label{supp:qualitative}

\newcommand{\suppqualcard}[3]{%
\begingroup
\setlength{\fboxsep}{5pt}\setlength{\fboxrule}{0.35pt}%
\fcolorbox{black!40}{white}{%
\begin{minipage}[t][1.94in][t]{\dimexpr\linewidth-2\fboxsep-2\fboxrule\relax}
\raggedright\setlength{\parskip}{1pt}%
{\setlength{\fboxsep}{0pt}%
\colorbox{black!7}{\parbox[c][14pt][c]{\linewidth}{\hspace{4pt}\textbf{#1}}}}\par
\vspace{3pt}
{\centering\includegraphics[width=0.90\linewidth,height=0.82in,keepaspectratio]{#2}\par}
\vspace{3pt}
#3
\end{minipage}}%
\endgroup}

\begin{table*}[!t]
\centering
\small
\setlength{\tabcolsep}{0pt}
\begin{tabular}{@{}p{0.47\textwidth}@{\hspace{0.06\textwidth}}p{0.47\textwidth}@{}}
\suppqualcard{(a) ImageNet200\_1}{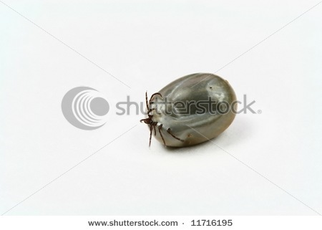}{%
What is the object in the image?\par
Reference: tick\par
PureLoRA: acorn\par
PureLoRA+: \textbf{tick}\par
Source weight: $17.84\%\to 30.74\%$}
&
\suppqualcard{(b) CLEVR}{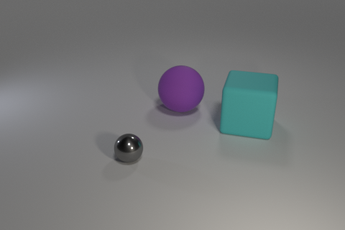}{%
Add 3 balls. How many balls exist?\par
Reference: 5\par
PureLoRA: 4\par
PureLoRA+: \textbf{5}\par
Source weight: $97.32\%\to 100.00\%$} \\
\noalign{\vskip 8pt}
\suppqualcard{(c) ChartQA}{}{%
How many bars are shown in the chart?\par
Reference: 3\par
PureLoRA: 2\par
PureLoRA+: \textbf{3}\par
Source weight: $32.29\%\to 99.00\%$}
&
\suppqualcard{(d) ACL-OCR}{}{%
what is written in the image?\par
Reference: ALLEN\par
PureLoRA: alen\par
PureLoRA+: \textbf{allen}\par
Source weight: $34.16\%\to 59.01\%$} \\
\noalign{\vskip 8pt}
\suppqualcard{(e) ChartQA}{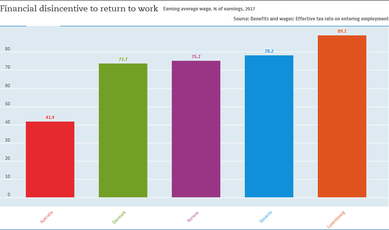}{%
How many bars are there in the graph?\par
Reference: 5\par
PureLoRA: \textbf{5}\par
PureLoRA+: 4\par
Source weight: $9.70\%\to 97.31\%$}
&
\suppqualcard{(f) CLEVR}{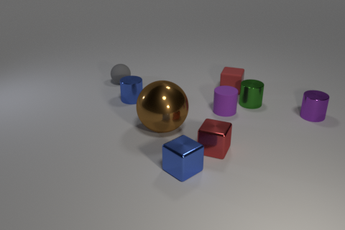}{%
Add 6 cubes. How many cubes are left?\par
Reference: 9\par
PureLoRA: 8\par
PureLoRA+: 8\par
Source weight: $97.62\%\to 100.00\%$}
\end{tabular}
\caption{FLEX examples: (a)--(d) improvements, (e) a regression, and (f) a persistent error. Correct model answers are bold. Source weight is the source-task expert's weight under PureLoRA and PureLoRA+. Questions omit common answer-format instructions.}
\label{tab:supp_qualitative}
\end{table*}

Table~\ref{tab:supp_qualitative} compares PureLoRA and PureLoRA+ on the same FLEX inputs, showing four improvements, one regression, and one persistent error. Answers are evaluated with each task's official scorer.

\subsection{Representative Improvements}
Cases (a)--(d) cover object recognition, counting with an instructed addition, chart reading, and text recognition. PureLoRA+ identifies a tick rather than an acorn, correctly counts two existing balls plus three added balls, counts all three chart bars, and transcribes ``ALLEN'' without dropping a letter. In (a), the highest-weight expert changes from ImageNet200\_5 to the source ImageNet200\_1 expert. In (b)--(d), the highest-weight expert already belongs to the source task under both systems. Improvements appear both when the top-ranked expert changes and when its identity stays fixed.

\subsection{Failure Cases}
In (e), PureLoRA+ counts four bars instead of five, while PureLoRA answers correctly. Its ChartQA expert receives 97.31\% of the weight. In (f), both systems answer eight for three existing cubes plus six added cubes, even though PureLoRA+ assigns nearly all weight to CLEVR. Counting remains incorrect in both cases despite high source-expert weights.

\FloatBarrier

\section{Routing Time and Storage}
\label{supp:efficiency}

WPM and RSC operate on cached frozen features and source labels. RSC fits its scalar objective without generative-model forward passes. Table~\ref{tab:efficiency} reports their time and storage costs at FLEX's final 34-task stage.

CPU timings use preloaded features on an Intel Xeon processor, excluding file I/O and feature extraction. Fitting and calibration use four threads and median component times from three runs after one warm-up; calibration sums score-construction and Newton times. Batch-one routing uses one thread and reports the median of 816 requests after 16 warm-up requests per method.

\begin{table}[t]
\centering
\small
\setlength{\tabcolsep}{3pt}
\renewcommand{\arraystretch}{1.10}
\begin{tabular*}{\linewidth}{@{\extracolsep{\fill}}lrrr@{}}
\toprule
\multicolumn{4}{@{}l}{\textit{(a) Time cost}} \\
Method & \shortstack{Statistics\\(s)} & \shortstack{Calibration\\(s)} & \shortstack{Weights\\(ms/input)} \\
\midrule
NCM$\times$28 & 0.48 & -- & 0.094 \\
+ WPM & 0.94 & -- & 0.302 \\
+ RSC & 0.48 & 0.43 & 0.094 \\
+ WPM + RSC & 0.94 & 0.94 & 0.302 \\
\bottomrule
\end{tabular*}
\vspace{4pt}
\begin{tabular*}{\linewidth}{@{\extracolsep{\fill}}lrrr@{}}
\toprule
\multicolumn{4}{@{}l}{\textit{(b) Additional storage}} \\
Method & \shortstack{Inference\\(MiB)} & \shortstack{Total\\(MiB)} & \shortstack{Total\\(\% of 34 LoRAs)} \\
\midrule
NCM$\times$28 & 0.00 & 0.00 & 0.00 \\
+ WPM & 2.10 & 37.02 & 2.86 \\
+ RSC & 0.00 & 35.10 & 2.71 \\
+ WPM + RSC & 2.10 & 69.86 & 5.39 \\
\bottomrule
\end{tabular*}
\caption{FLEX routing time and extra storage, sharing CLIP features and lossless encoding. Storage is relative to NCM$\times$28; total includes retained features. Each rank-8 BF16 LoRA occupies 38.125\,MiB; all 34 occupy 1,296.25\,MiB. CPU timing settings are described in this section.}
\label{tab:efficiency}
\end{table}

WPM fitting takes 0.94\,s from cached features. Score construction and RSC optimization take 0.43\,s with cosine matching and 0.94\,s with WPM. Computing expert weights takes 0.302\,ms per input with WPM, compared with 0.094\,ms for NCM. RSC uses the same online softmax.

With lossless feature encoding and symmetric-matrix packing, WPM+RSC adds 2.10\,MiB of inference state and 69.86\,MiB including retained features, relative to equally encoded NCM. The latter is 5.39\% of the 34-expert BF16 LoRA pool.

\FloatBarrier

\section{Centered Cosine, Diagonal Covariance, and Full WPM}
\label{supp:wpm-geometry-ablation}

This ablation examines which components of WPM improve expert matching on FLEX: removing a feature component shared across tasks, weighting feature dimensions by their within-task variation, or additionally modeling correlations between dimensions. We compare three matching geometries after all 34 tasks.

For modality $m$, let $\mu_i^m$ be the prototype of task $i$, $c_m$ the mean of all geometry features, and $\widehat\Sigma_m$ the OAS-shrunk covariance estimate~\cite{5484583} of within-task residuals. Each condition applies the same transform to a query feature and every eligible task prototype after centering by $c_m$ and before computing cosine similarity: centered cosine uses the identity transform; diagonal covariance scales each dimension by the inverse square root of the corresponding diagonal entry of $\widehat\Sigma_m$; and full WPM applies $\widehat\Sigma_m^{-1/2}$. The latter two use the same covariance estimate.

\begin{table}[H]
\centering
\small
\setlength{\tabcolsep}{6pt}
\renewcommand{\arraystretch}{1.12}
\begin{tabular*}{\linewidth}{@{\extracolsep{\fill}}lrrr@{}}
\toprule
Matching geometry & $\mathcal M\uparrow$ & $\mathcal G\uparrow$ & $\mathcal R\uparrow$ \\
\midrule
Centered cosine & 59.05 & 73.11 & 81.06 \\
Diagonal covariance & 59.13 & 73.80 & 81.75 \\
Full WPM & \textbf{59.85} & \textbf{79.73} & \textbf{85.68} \\
\bottomrule
\end{tabular*}
\caption{Matching-geometry ablation after all 34 FLEX tasks (seed 42, rank-8 ECS expert pool). $\mathcal M$ is the equally weighted mean of official task test scores; $\mathcal G$ is the task-averaged source-expert weight; $\mathcal R$ is the sample-weighted strict source-expert matching rate.}
\label{tab:supp-i-geometry}
\end{table}

Compared with centered cosine, diagonal covariance increases $\mathcal M$ by $0.08$ points, $\mathcal G$ by $0.70$ percentage points, and $\mathcal R$ by $0.69$ percentage points. Compared with diagonal covariance, full WPM increases the three metrics by $0.72$ points, $5.93$ percentage points, and $3.93$ percentage points, respectively.

\FloatBarrier

\section{Performance as the Task Sequence Grows}
\label{supp:sequence-growth}

Final-stage scores show performance only after all tasks have been learned and do not reveal how earlier tasks behave as new experts are added. We therefore track scores on fixed task test sets and the mean score over seen tasks during the FLEX sequence.

\begin{figure*}[!t]
\centering
\begin{minipage}[t]{0.485\textwidth}
\centering\includegraphics[width=0.90\linewidth]{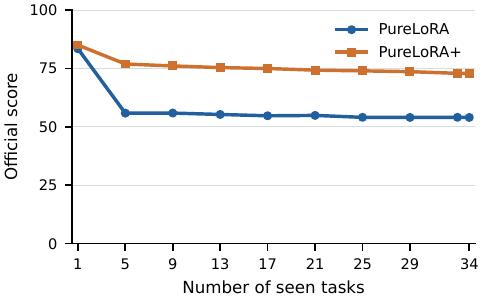}\\[-1pt]
\small (a) ImageNet200\_1
\end{minipage}\hfill
\begin{minipage}[t]{0.485\textwidth}
\centering\includegraphics[width=0.90\linewidth]{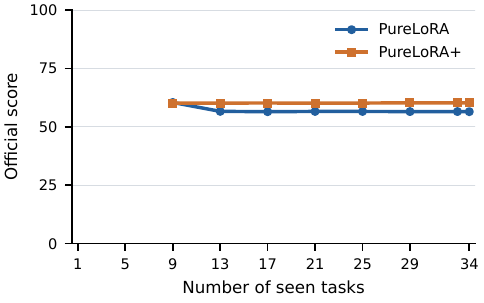}\\[-1pt]
\small (b) Vizcap
\end{minipage}
\par\vspace{3pt}
\begin{minipage}[t]{0.485\textwidth}
\centering\includegraphics[width=0.90\linewidth]{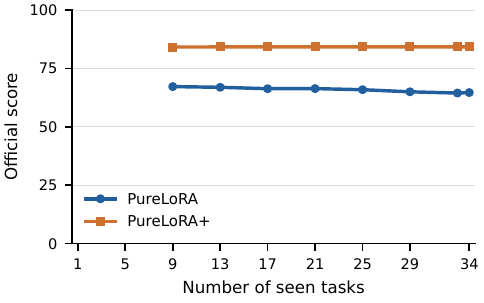}\\[-1pt]
\small (c) IconQA
\end{minipage}\hfill
\begin{minipage}[t]{0.485\textwidth}
\centering\includegraphics[width=0.90\linewidth]{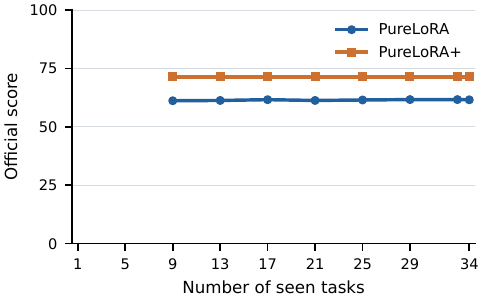}\\[-1pt]
\small (d) CLEVR
\end{minipage}
\par\vspace{3pt}
\begin{minipage}[t]{0.485\textwidth}
\centering\includegraphics[width=0.90\linewidth]{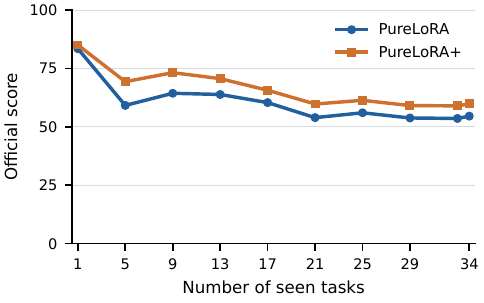}\\[-1pt]
\small (e) Seen-task mean $\mathcal M_t$
\end{minipage}
\caption{Performance at ten sampled stages of the 34-task FLEX sequence. Panels (a)--(d) use each task's fixed, complete official test set from the first sampled stage after its introduction; panel (e) averages the official scores of all tasks seen at each stage. ImageNet200\_1, IconQA, and CLEVR use Accuracy; Vizcap uses the official caption Average. PureLoRA uses one-epoch experts trained on all available task-training examples and NCM routing. PureLoRA+ uses ECS-selected experts trained on fitting splits and WPM+RSC routing. Stage-34 points correspond to the final evaluations in Table~\ref{tab:flex-main}. All panels share a 0--100 vertical scale and report results from seed 42.}
\label{fig:supp-sequence-growth}
\end{figure*}

We compare PureLoRA and PureLoRA+ at stages $t\in\{1,5,9,13,17,21,25,29,33,34\}$. Four panels in Fig.~\ref{fig:supp-sequence-growth} show ImageNet200\_1, Vizcap, IconQA, and CLEVR, each on the same complete official test set at every sampled stage after its introduction. The fifth panel shows the equally weighted mean of official scores over all tasks seen by stage $t$:
\begin{equation}
\mathcal M_t=\frac{1}{t}\sum_{i=1}^{t}S_i^{(t)},
\label{eq:supp-sequence-growth}
\end{equation}
where $S_i^{(t)}$ is the official test score of task $i$ at stage $t$. PureLoRA uses the standard one-epoch, full-training-data expert pool with NCM routing, whereas PureLoRA+ uses ECS-selected experts with WPM and RSC. Here we compare the full PureLoRA and PureLoRA+ pipelines across stages.

PureLoRA+ reaches a final seen-task mean of 59.85, compared with 54.60 for PureLoRA, while the representative tasks follow different trajectories. On ImageNet200\_1, the two methods score 85.03 and 83.47 at stage 1, then 76.90 and 55.87 at stage 5, respectively. Their gap therefore widens mainly as the first five tasks are introduced and remains substantial through stage 34, where they score 72.90 and 54.03. On Vizcap, PureLoRA+ and PureLoRA score 60.19 and 60.44 at stage 9, respectively, but 60.19 and 56.63 at stage 13; the widening gap coincides with a decline in PureLoRA's score. PureLoRA+ leads on CLEVR from its first sampled stage, reaching 71.43 versus 61.57 at stage 34.

ImageNet and the classification tasks introduced after it share the same prompt format and require fine-grained class names as output. At stage 5, PureLoRA assigns an average weight of about 37.9\% to the expert originating from ImageNet200\_1, compared with about 75.1\% for PureLoRA+. PureLoRA assigns an average weight of about 28.9\% to the ImageNet200\_2 expert, which is the top-choice expert for 824 of the 3,000 test samples, making it the main competing expert. Per-sample results also show that some PureLoRA errors produce names that are semantically related but do not match the target class, such as \emph{fish} for \emph{tench} and \emph{shark} for \emph{great white shark}. Thus, the two methods show a large gap on this test set, of about 18 points.

On the Vizcap test set, both methods route almost all inputs to the correct expert at stage 9, and their scores are also close (60.19 versus 60.44). By stage 13, the average weight PureLoRA assigns to the Vizcap expert falls to about 84\%, but it remains the top-choice expert for the vast majority of samples; the final gap is 3.81 points. Additionally, under the same WPM/RSC routing, replacing the single-epoch expert with the ECS expert improves the score by only 0.96 points. These results suggest that the Vizcap expert is already strong, that a single epoch of training is largely sufficient, and that extended training brings limited additional gains.

\FloatBarrier

\section{Task-Wise Epochs Selected by ECS}
\label{supp:ecs-epochs}

Tables~\ref{tab:supp-ecs-epochs-ut} and~\ref{tab:supp-ecs-epochs-flex} list the checkpoint epochs retained by ECS for rank-8 experts in the main experiments. UCIT and TriGap use seed 42 and candidate epochs $\{1,2,3,3.5\}$; FLEX uses seeds 42--44 and candidate epochs $\{1,2,3\}$.

\begin{table}[t]
\centering
\footnotesize
\setlength{\tabcolsep}{3pt}
\renewcommand{\arraystretch}{1.05}
\begin{tabular*}{\linewidth}{@{\extracolsep{\fill}}lrlr@{}}
\toprule
UCIT task & Epoch & TriGap task & Epoch \\
\midrule
ImageNet-R & 3.5 & PMCVQA & 1 \\
ArxivQA & 3 & DocVQA & 3 \\
Vizcap & 2 & ChartQA & 2 \\
IconQA & 3 & IconQA & 3.5 \\
CLEVR & 3 & InfographicVQA & 2 \\
Flickr30k & 1 & ArxivQA & 3 \\
 & & Roadside & 3 \\
 & & ChemVQA & 3.5 \\
 & & FloodNetVQA & 3 \\
 & & CLEVR & 3.5 \\
\bottomrule
\end{tabular*}
\caption{ECS-retained checkpoint epochs on UCIT and TriGap (seed 42, rank-8 experts). Tasks follow their sequence order; selection uses official validation generation scores.}
\label{tab:supp-ecs-epochs-ut}
\end{table}

Different tasks select different epochs. On UCIT, Flickr30k retains epoch 1, Vizcap epoch 2, and ImageNet-R epoch 3.5. On TriGap, PMCVQA retains epoch 1, ChartQA and InfographicVQA epoch 2, and IconQA, ChemVQA, and CLEVR epoch 3.5. The validation scores explain these selections: UCIT Flickr30k scores 42.75 at both epochs 1 and 2, then drops to 39.91 at epoch 3.5; TriGap CLEVR rises from 52.73 at epoch 1 to 66.02 at epoch 3.5.

\begin{table}[t]
\centering
\footnotesize
\setlength{\tabcolsep}{3pt}
\renewcommand{\arraystretch}{0.93}
\begin{tabular*}{\linewidth}{@{\extracolsep{\fill}}lrrr@{}}
\toprule
FLEX task & Seed 42 & Seed 43 & Seed 44 \\
\midrule
ImageNet200\_1 & 3 & 3 & 3 \\
ImageNet200\_2 & 3 & 2 & 3 \\
ImageNet200\_3 & 3 & 3 & 3 \\
ImageNet200\_4 & 3 & 2 & 2 \\
ImageNet200\_5 & 3 & 2 & 3 \\
ArxivQA & 2 & 3 & 2 \\
Vizcap & 3 & 2 & 1 \\
IconQA & 3 & 3 & 3 \\
CLEVR & 3 & 3 & 3 \\
Flickr30k & 2 & 1 & 2 \\
ScienceQA & 3 & 3 & 3 \\
TextVQA & 1 & 3 & 2 \\
GQA & 3 & 2 & 2 \\
VQAv2 & 2 & 1 & 2 \\
OCRVQA & 3 & 1 & 2 \\
PMCVQA & 2 & 3 & 1 \\
DocVQA & 3 & 3 & 2 \\
ChartQA & 2 & 2 & 3 \\
InfographicVQA & 2 & 2 & 2 \\
Roadside & 2 & 3 & 3 \\
ChemVQA & 3 & 3 & 3 \\
FloodNetVQA & 3 & 3 & 3 \\
AI2D & 3 & 3 & 2 \\
AOKVQA & 2 & 1 & 2 \\
OKVQA & 1 & 1 & 1 \\
ArtVQA & 2 & 1 & 1 \\
MathVista & 2 & 3 & 3 \\
PathVQA & 2 & 3 & 3 \\
PlantVillageVQA & 3 & 2 & 3 \\
SLAKE & 3 & 3 & 3 \\
VQARAD & 3 & 3 & 3 \\
ACL-OCR & 3 & 3 & 3 \\
TQA & 2 & 1 & 1 \\
StockQA & 3 & 3 & 3 \\
\bottomrule
\end{tabular*}
\caption{ECS-retained checkpoint epochs on FLEX for training seeds 42--44 (rank-8 experts). Each seed selects from $\{1,2,3\}$ using its own official validation generation scores on the shared split. Task names follow the display names in the main paper.}
\label{tab:supp-ecs-epochs-flex}
\end{table}

On FLEX, 14, 15, and 16 of the 34 tasks retain a checkpoint before epoch 3 for seeds 42, 43, and 44, respectively. Thirteen tasks select the same epoch across all three seeds, while the selections differ for the other 21. For example, TextVQA selects epochs 1, 3, and 2, respectively, whereas OKVQA selects epoch 1 in all three runs.

\FloatBarrier

\FloatBarrier
\end{document}